%% file: main.tex
\documentclass[10pt,twocolumn,letterpaper]{article}

\usepackage[pagenumbers]{cvpr} %

\input{preamble}

\definecolor{cvprblue}{rgb}{0.21,0.49,0.74}
\usepackage[pagebackref,breaklinks,colorlinks,allcolors=cvprblue]{hyperref}

\def\confName{CVPR}
\def\confYear{2027}

\title{\texorpdfstring{\raisebox{-0.15em}{\includegraphics[height=1.0em]{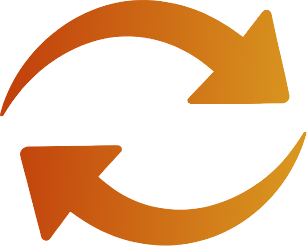}}\,}{}\ourmethod: Aligning System 1 and System 2 \\in Agentic Robotics via Reinforcement Learning}

\author{Junwei Yu$^{1*}$ \quad Tsung-Han Wu$^{1*}$ \quad Zirui Wang$^{1}$ \quad Fangzhou Zhao$^{1}$ \quad Guanyou Li$^{1}$\\
Joseph E. Gonzalez$^{1}$ \quad Adam Yala$^{1,2}$ \quad David M. Chan$^{1\dagger}$ \quad XuDong Wang$^{1,3\dagger\ddagger}$ \quad Trevor Darrell$^{1\dagger}$\\[0.5em]
$^{1}$UC Berkeley \quad $^{2}$UCSF \quad $^{3}$Duke University\\[0.6em]
{\normalsize
{\faGlobe}\,\href{https://InSync-robotics.github.io}{\textbf{\textcolor{magenta}{Project Page}}}\hspace{1.5em}
{\faGithub}\,\href{https://github.com/InSync-robotics/InSync}{\textbf{\textcolor{magenta}{Code}}}\hspace{1.5em}
\raisebox{-0.2em}{\includegraphics[height=1.1em]{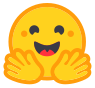}}\,\href{https://huggingface.co/insync-robotics}{\textbf{\textcolor{magenta}{Models \& Data}}}%
}
}

\begin{document}
\maketitle

{\renewcommand\thefootnote{}\footnotetext{*Equal contribution. $^\dagger$Equal advising. $^\ddagger$Project lead.}}
\input{sec/0_abstract}
\input{sec/1_intro}
\input{sec/3_method}

\input{sec/4_experiments}
\input{sec/2_related_work}

\input{sec/5_conclusion}

\section*{Acknowledgements}
We thank Dengyuhan Dai for helping with figure design.
We thank Zhiyang Jiang for the support throughout this project.
We thank Yutian Chen, Junyi Zhang, Letian Fu, Berke G\"{o}kmen, Fiona Ryan, Heekyung (Anne) Lee, and Kumar Krishna Agrawal for their helpful discussions and feedback.

\section*{LLM Usage Statement}
We used LLMs to polish the writing of this paper and to assist with code implementation and experiments. All research ideas come from the authors. The authors have verified all LLM-assisted content and take full responsibility for the paper.
{
    \small
    \bibliographystyle{ieeenat_fullname}
    \bibliography{main}
}

\clearpage
\appendix
\numberwithin{equation}{section}
\numberwithin{figure}{section}
\numberwithin{table}{section}
\numberwithin{algorithm}{section}
\setcounter{equation}{0}
\setcounter{figure}{0}
\setcounter{table}{0}
\maketitlesupplementary
\input{sec/6_appendix_v2}

\end{document}

%% file: preamble.tex
\usepackage{algorithm}
\usepackage{algpseudocode}
\usepackage{tabularx}
\usepackage{colortbl}
\usepackage{fontawesome5}    %
\usepackage[most]{tcolorbox}
\definecolor{MARSRed}{HTML}{E66B2E}
\definecolor{MARSTableHighlight}{HTML}{FEF4EA}
\newtcolorbox{findingbox}{
  enhanced,
  colback=MARSRed!4!white,
  colframe=MARSRed,
  boxrule=0.5mm,
  left=1mm, right=1mm, top=1mm, bottom=1mm,
  before skip=5pt, after skip=5pt,
}

\newcolumntype{L}{>{\raggedright\arraybackslash}X}

\definecolor{insync1}{HTML}{C2410C}
\definecolor{insync2}{HTML}{C04C10}
\definecolor{insync3}{HTML}{BE5714}
\definecolor{insync4}{HTML}{BB6317}
\definecolor{insync5}{HTML}{B96E1B}
\definecolor{insync6}{HTML}{B7791F}
\newcommand{\insyncgrad}{\textcolor{insync1}{I}\textcolor{insync2}{n}\textcolor{insync3}{S}\textcolor{insync4}{y}\textcolor{insync5}{n}\textcolor{insync6}{c}}
\newcommand{\ourmethodbold}{\texorpdfstring{\textbf{\textsc{\insyncgrad}}}{InSync}\xspace}
\newcommand{\ourmethod}{\texorpdfstring{\textsc{\insyncgrad}}{InSync}\xspace}

%% file: sec/0_abstract.tex
\begin{abstract}
Combining System 2 VLM planners with System 1 low-level policies is a powerful approach to agentic robotics.
However, existing VLM planners often fail to track the outcomes of System 1 action execution, leading to commands that conflict with the current world state.
To address this issue, we introduce \ourmethod, the first reinforcement learning (RL) framework for agentic robotics to explicitly align System 2 planning with System 1 execution through turn-level feedback.
\ourmethod extends GRPO with a world-state verifier that provides rewards at two stages. 
Before execution, the verifier checks whether proposed commands account for expected state changes;
after execution, it checks whether subsequent plans adapt to actual execution outcomes. 
The verifier is used only during training, so the planner requires no privileged world-state information at inference. Our framework supports a wide range of low-level policies, including symbolic skill executors, VLAs, and WAMs. Across EB-ALFRED and RoboLab-120, \ourmethod consistently outperforms existing RL baselines with up to 4.5$\times$ better training efficiency than GRPO. 
Furthermore, \ourmethod generalizes to unseen environments and tasks, achieving at least 1.3$\times$ higher task success and 3$\times$ fewer planning inconsistencies than prior agentic RL methods on EB-Habitat.
It also transfers across low-level policies from $\pi_{0.5}$ to Cosmos3-Nano-Policy without further training.
\end{abstract}

%% file: sec/1_intro.tex
\section{Introduction}
\label{sec:intro}

\begin{figure}[t]
\centering
\includegraphics[width=\columnwidth]{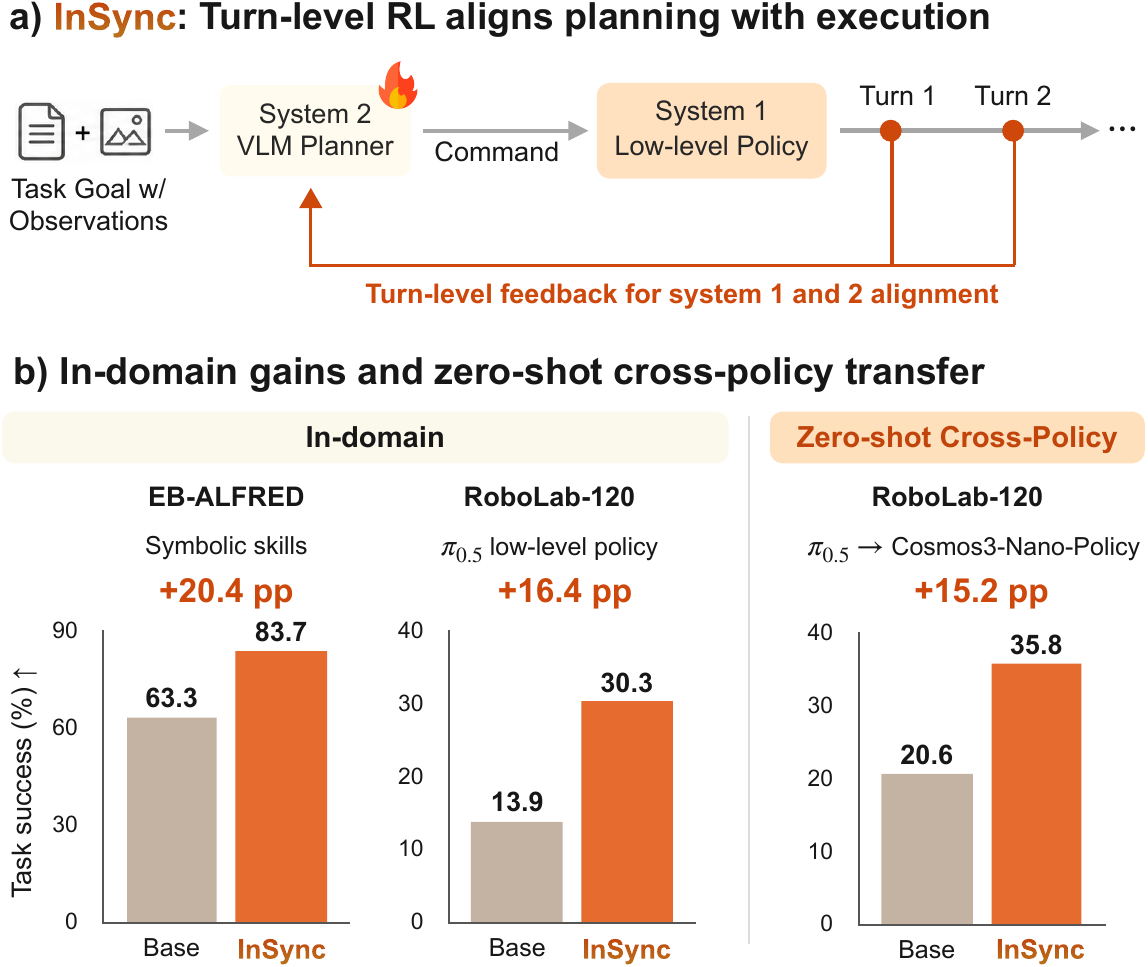}
\caption{\textbf{\ourmethod aligns System 2 planning with System 1 execution.}
\textbf{(a)} In a dual-system agentic robotic learning, the System 2 VLM planner issues a command at each turn, and the System 1 low-level policy executes it. \ourmethod trains the planner with turn-level rewards that penalize misalignment between planning and execution.
\textbf{(b)} \ourmethod substantially improves task success over the base VLM planner on EB-ALFRED and RoboLab-120 with vague instructions. The trained planner also generalizes to a different low-level policy without further training.
}
\vspace{-1em}
\label{fig:teaser}
\end{figure}

\begin{figure*}[t]
    \centering
    \includegraphics[width=\linewidth]{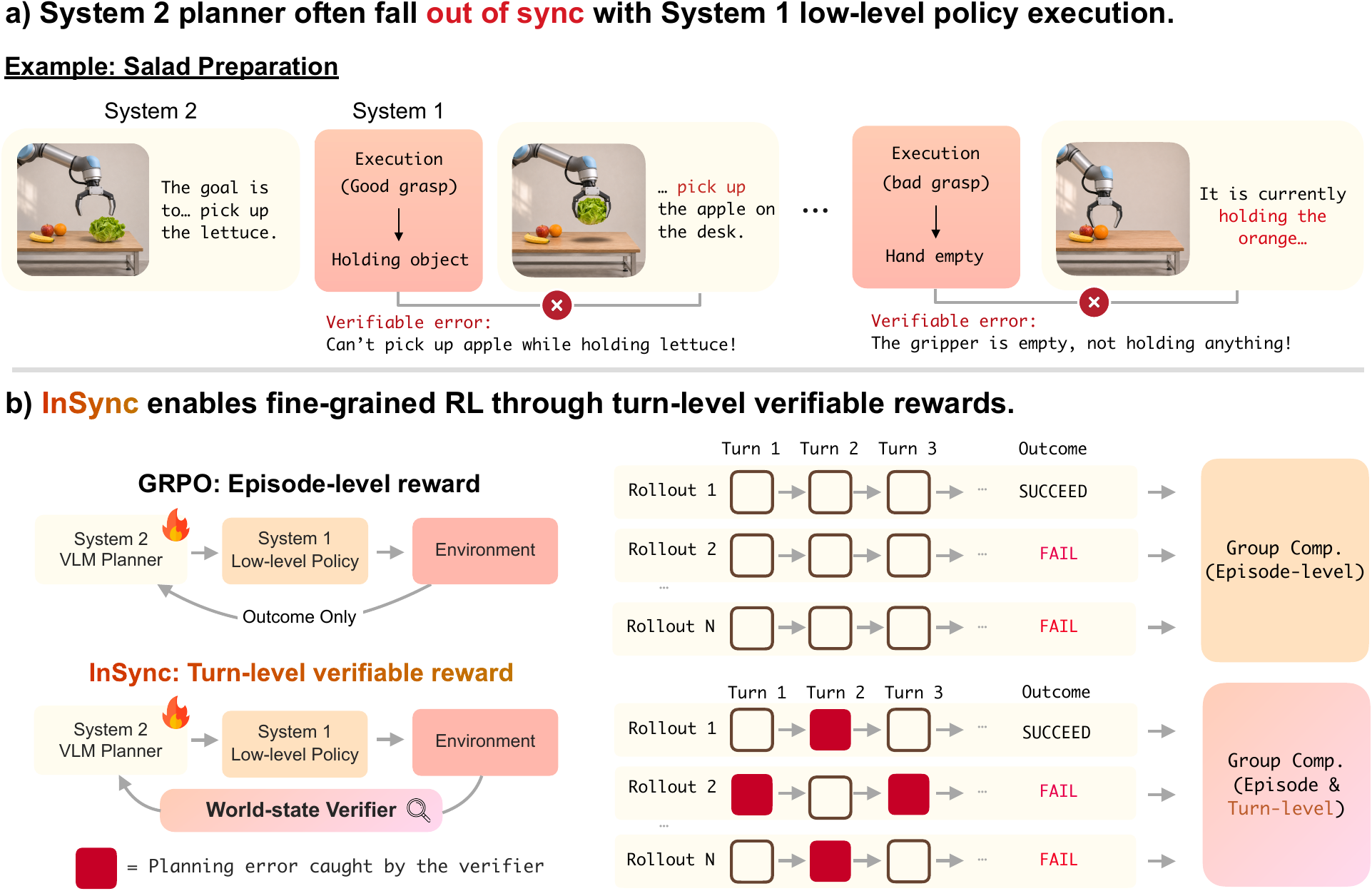}
\caption{\textbf{\ourmethod turns verifiable planning errors into fine-grained RL supervision.}
\textbf{(a)} Existing System 2 planners often fail to account for the evolving world state, leading to commands inconsistent with preceding actions or actual execution outcomes. As illustrated, the planner may attempt to pick up another object while already holding one, or incorrectly assume an object is held despite a failed grasp.
\textbf{(b)} Conventional GRPO assigns episode-level success rewards shared across all turns. In contrast, \ourmethod introduces a world-state verifier to identify inconsistent turns (red) and incorporates these turn-level penalties into group-based policy optimization, discouraging planning errors even in successful rollouts while preserving episode-level success reward.}
\label{fig:rl_credit}
\end{figure*}

Recent agentic robotic systems widely adopt a dual-system architecture combining high-level planning with low-level execution.  Inspired by studies of human cognition~\cite{kahneman2011thinking}, this design leverages the complementary roles of slow, deliberate reasoning (System 2) and fast, automatic processing (System 1). In this setup, vision-language models (VLMs) serve as System 2 planners that generate high-level commands, while System 1 low-level policies execute them~\cite{chen2026volo, shi2025hi}. These low-level policies range from predefined robotic skills~\cite{ahn2022saycan} to vision-language-action models (VLAs)~\cite{black2024pi_0,intelligence2025pi_} and world action models (WAMs)~\cite{ye2026dreamzero,yuan2026fast}.

This separation between planning and execution introduces a key challenge: existing VLM planners often fail to account for how policy execution changes the world. This misalignment between System 1 and System 2 leads to inconsistent commands and poor adaptation to execution feedback. As an example in \autoref{fig:rl_credit} (a), a planner may attempt to pick up another object while already holding one, or proceed as if an object has been grasped despite receiving feedback that the grasp failed. Reinforcement learning (RL) post-training offers a natural approach to improving these planners. Existing RL approaches \cite{guo2025deepseek} rely on episode-level rewards that cannot identify such misalignment at individual turns. As a result, planning errors may go unpenalized in successful rollouts, while failed rollouts provide little guidance on which decisions went wrong.

We introduce \ourmethodbold, the first RL framework for agentic robotics to explicitly align System 2 planning with System 1 execution through feedback on individual planning decisions.
In addition to the task reward, \ourmethod uses a \emph{world-state verifier} to evaluate plans before and after execution.
\emph{Before execution}, the verifier checks if each proposed command accounts for the expected effects of earlier commands in the same plan.
\emph{After execution}, it checks if subsequent plans adapt to actual execution outcomes.
As shown in \autoref{fig:rl_credit} (b), the verifier uses training-time world-state information, like object locations and the robot's holding state, to identify planning errors and assign credit to individual turns. The trained planner requires neither the verifier nor privileged state information at inference time.

We evaluate \ourmethod across two agentic robotic control settings: EB-ALFRED with predefined robotic skills and RoboLab-120 with frozen pretrained VLA ($\pi_{0.5}$) and WAM (Cosmos3) policies. 
On EB-ALFRED, \ourmethod improves task success with two System 2 VLMs (Qwen3.5-4B and Gemma-4-E4B-it), outperforming GRPO by up to 11.0 percentage points and the strongest prior agentic RL baseline, GiGPO, by 4.0 points.
On the vague-instruction set of RoboLab-120, \ourmethod also improves performance with both VLA and WAM low-level policies, achieving 30.3\% and 40.8\% task success, respectively.
Beyond in-domain performance, \ourmethod learns transferable System 2 planning capabilities that generalize to unseen environments, achieving at least 1.3$\times$ higher task success and 3$\times$ fewer planning inconsistencies than prior agentic RL methods on EB-Habitat.
The trained planner also transfers from $\pi_{0.5}$ to Cosmos3-Nano-Policy without further training.

Our contributions are as follows:
\begin{enumerate}
\item We introduce \ourmethodbold, the first agentic robotic RL framework to explicitly align System 2 planning with System 1 execution through a world-state verifier and turn-level rewards.

\item \ourmethodbold consistently outperforms GRPO and prior agentic RL methods across diverse robotic policies (VLA/WAM), achieving 83.7\% task success on EB-ALFRED (+11.0 points over GRPO) and 30.3\% with $\pi_{0.5}$ (VLA) on RoboLab-120. With Cosmos3 (WAM), it achieves 40.8\%, surpassing its native reasoner (28.6\%) and GRPO (34.2\%).

\item \ourmethodbold learns transferable System 2 planning capabilities that generalize across environments, tasks, and low-level policies. On EB-Habitat and held-out RoboLab tasks, it achieves at least 1.17$\times$ higher task success and 3$\times$ fewer planning inconsistencies than GRPO. The planner generalizes from EB-ALFRED to EB-Habitat and transfers from $\pi_{0.5}$ to Cosmos3-Nano-Policy without further training.

\end{enumerate}

%% file: sec/3_method.tex
\section{Aligning System 1 and System 2 through RL}
\label{sec:method}

We introduce \ourmethod, an RL framework for agentic robotics that trains a System 2 VLM planner while keeping the System 1 policy fixed. The framework enables VLM planner to output language commands aligned with the state of VLA/WAM policies and the environment. We first describe the problem setup in \autoref{subsec:preliminaries}. Then we introduce a world-state verifier that provides fine-grained reward signals for \ourmethod training in \autoref{subsec:world_state_verifier}, and finally present \ourmethod RL training algorithm in \autoref{subsec:policy_optimization}.

\subsection{Problem Setup}
\label{subsec:preliminaries}

In agentic robotic tasks, a VLM planner directs a low-level policy to interact with an environment over multiple turns to complete a given task instruction $g$. 
At turn $t$, the VLM receives a camera observation $o_t$ and the interaction history $h_t$ of earlier turns.
The policy $\pi_\theta$ generates a language plan consist of $m_t$ commands,
\begin{equation}
    y_t=(c_{t,1},\ldots,c_{t,m_t})
    \sim \pi_\theta(\cdot\mid g,h_t,o_t).
    \label{eq:plan}
\end{equation}
The low-level policy executes the commands in $y_t$ in order.
After execution, the planner receives a new observation $o_{t+1}$, and the history is updated with $y_t$ to form $h_{t+1}$.
An episode succeeds when the task is completed and fails when the step budget is exhausted.

\begin{algorithm*}[t]
\caption{\ourmethod RL training.}
\label{alg:insync}
\begin{algorithmic}[1]
\Require planner $\pi_\theta$, planner initialization $\pi_{\mathrm{ref}}$, world-state verifier $\mathcal{V}$, start contexts $\mathcal{D}$, group size $G$, batch size $B$
\State $\mathcal{B}\gets\emptyset$
\While{$|\mathcal{B}|<B$} \Comment{dynamic sampling}
  \State sample a start context $(g,h_0,o_0)\sim\mathcal{D}$ from training data
  \For{rollout $i=1,\ldots,G$}
    \For{turn $t=1,2,\ldots$ until the episode ends}
      \State the planner samples a plan $y_{i,t}\sim\pi_\theta(\cdot\mid g,h_t,o_t)$; the low-level runs it and update $\mathcal{V}$
      \State $v_{i,t}\gets$ number of new inconsistencies $\mathcal{V}$ identifies in turn $t$ \Comment{checked against the world state}
    \EndFor
    \State $R_i\gets S_i-\lambda\sum_t v_{i,t}$, floored at $\phi$ if the task succeeds \Comment{episode-level reward}
  \EndFor
  \State add the group to $\mathcal{B}$ unless $R_1,\ldots,R_G$ are all equal
\EndWhile
\State compute the advantage $A_{i,t}$ of every turn in $\mathcal{B}$ \Comment{Eq.~\ref{eq:mt_adv}: episode-level outcome, with penalty on inconsistent turns}
\State update $\theta$ with a clipped policy-gradient loss on $A_{i,t}$, a KL penalty to $\pi_{\mathrm{ref}}$, and an entropy bonus
\end{algorithmic}
\end{algorithm*}
\subsection{World-state Verifier}
\label{subsec:world_state_verifier}

Prior agentic RL frameworks optimize task rewards, including outcome rewards and intermediate progress signals~\cite{wang2025ragen,wang2026ragen2}. 
However, the success reward is shared equally across all turns of a rollout, so the planner receives no signal about which turns caused the outcome.
This gap is particularly important in robotic control, where actions continually change object and robot states~\cite{ahn2022saycan,huang2022inner,liu2023reflect}. 
For example, if a grasp fails, a subsequent placement action becomes invalid even if the original plan was feasible. 
We therefore introduce a world-state verifier $\mathcal{V}$ that checks state consistency and provides fine-grained reward signals for training the System 2 planner.

\noindent \textbf{World-state verification.}
The verifier tracks the world state and checks whether each planner command is consistent with it.
We consider two types of System 1.
With predefined skills, the planner chooses commands from a fixed set, such as ``pick up the apple'' or ``open the fridge''. The simulator executes each skill and rejects invalid ones.
Here, the verifier tracks object states, such as whether the fridge is open or the hand is occupied. It flags commands such as opening a fridge that is already open, picking up an object with an occupied hand, or repeating a rejected command when nothing has changed.
With a low-level policy such as $\pi_{0.5}$, the planner issues free-form language commands, and the policy does not report failures.
Here, the verifier tracks object poses and the gripper state. It identifies the target object and the gripper state that each command requires, e.g., ``drop the bottle into the pail'' requires a bottle in the gripper.
The verifier is rule-based and does not use a learned model or an LLM judge.
Among 152 manually inspected commands flagged with learned policies, 144 are true inconsistencies.
The verifier is only used during training, so the planner needs no privileged state at inference time.
We provide the full verifier details in Appendix.

\subsection{\ourmethodbold RL Training Pipeline}
\label{subsec:policy_optimization}

\paragraph{Training rollouts generation.}
We optimize the VLM planner while keeping the low-level policy fixed. Algorithm~\ref{alg:insync} summarizes one training step. We first sample a start context $c=(g,h_0,o_0)$ from our training data.
Starting from this context, the planner interacts with the environment over multiple turns until the episode ends. 
We then use the resulting rollout and its success or failure outcome to optimize the policy $\pi_\theta$ using RL. 

The binary success reward tells us whether the full trajectory succeeds, but does not identify which planner decisions deserve credit or penalty.
This observations inspires us to leverage the world-state verifier to generate turn-level fine-grained rewards for effective alignment of 2 systems.

\noindent \textbf{Reward design.}
\label{sec:reward}
Each rollout is rewarded for task success and penalized for each verified inconsistency.
For a rollout containing $K$ turns, let $S\in\{0,1\}$ indicate whether the task succeeds, and let $v_t$ denote the number of inconsistencies introduced at turn $t$. 
The total inconsistency count is
$V=\sum_{t=1}^{K}v_t$. 
We define the trajectory-level total reward as
$
    R = S-\lambda V,
    \label{eq:reward}
$
where $\lambda\geq 0$ controls the penalty for each verified
inconsistency. 
With $\lambda>0$, rollouts with the same task outcome receive different rewards when they differ in planning inconsistencies, so even uniformly successful or failed groups provide a learning signal.
To preserve task completion as the primary objective, we apply a success floor $\phi$:
\begin{equation}
    R\leftarrow\max(R,\phi)
    \quad \text{if } S=1,
    \label{eq:success_floor}
\end{equation}
where $0<\phi\leq 1$. Here $R$ is the final reward for the entire rollout, sharing across all turns. 

\noindent \textbf{Rollout sampling and filtering.}
We optimize the policy using GRPO~\cite{shao2024deepseekmath}.
For each start context, we sample a group of $G$ rollouts, indexed by $i$.
We use $S_i$, $V_i$, $K_i$, and $R_i$ for the success indicator, inconsistency count, number of turns, and reward of rollout $i$, and $v_{i,t}$ for its new inconsistencies at turn $t$. 
Following DAPO~\cite{yu2026dapo}, we adopt dynamic sampling, which ignores groups whose rollouts receive identical rewards during training.
With \ourmethod, rollouts inside one group may contain different number of planning inconsistencies. 
Therefore, the reward variance for \ourmethod is richer than standard GRPO.
We update $\pi_\theta$ using a clipped policy-gradient objective, a KL penalty relative to the reference policy $\pi_{\mathrm{ref}}$,
and a small entropy bonus.

\noindent \textbf{Turn-level fine-grained credit assignment.}
GRPO gives every turn of a rollout the same advantage based on the task outcome. 
\ourmethod computes a turn-level advantage $A_{i,t}$ that shares the task outcome across turns and penalizes the turns the world-state verifier flags (\autoref{fig:rl_credit}b).
Thus, a successful rollout can still penalize its inconsistent turn while reinforcing the rest.
To this end, we distribute the rollout's total inconsistency penalty across its turns in proportion to the inconsistencies each turn introduces:
\begin{equation}
    w_{i,t}=
    \begin{cases}
        v_{i,t}/V_i, & V_i>0,\\
        1/K_i, & V_i=0.
    \end{cases}
    \label{eq:error_weight}
\end{equation}

Let $\bar S$, $\bar R$, and $\bar K$ denote the group means of task success, final reward, and number of turns. 
We assign turn $t$ the advantage
\begin{equation}
    A_{i,t}
    =\bar K\left[
        \frac{S_i-\bar S}{K_i}
        -(S_i-R_i)w_{i,t}
        +\frac{\bar S-\bar R}{K_i}
    \right],
    \label{eq:mt_adv}
\end{equation}
The first term spreads the group-relative success signal evenly over the turns following standard agentic RL pipeline. 
The second term is introduced by \ourmethod, which applies the rollout's penalty $S_i-R_i$ to its flagged turns according to $w_{i,t}$. 
The third adds back the group's mean penalty, so the advantages stay centered. 
Each turn's advantage is applied to all tokens of its response.

For example, consider two successful rollouts with two turns, using $\lambda=0.5$ and $\phi=0.2$. 
The first has no inconsistencies and receives reward $1$; the second introduces one inconsistency in its first turn and receives reward $0.5$. 
Their turn advantages are $(+0.25,+0.25)$ and $(-0.75,+0.25)$ respectively. The inconsistent turn receives negative credit, while the later successful response still receives positive credit. 
This design enables \ourmethod to leverage both the episode-level success signal and the turn-level inconsistency penalty for effective RL training.

%% file: sec/4_experiments.tex
\section{Experiments}
\label{sec:experiments}

Our experiments address two main questions:
(1) \textbf{Effectiveness:} Does \ourmethod outperform existing System 1--System 2 agentic robotic frameworks and standalone low-level policies?
(2) \textbf{Generalization:} Does \ourmethod learn transferable planning capabilities across unseen environments and different low-level policies, rather than overfitting to a specific execution interface?

\subsection{Experimental Setup}
\label{sec:setup}

We evaluate \ourmethod in two System 1 settings: EmbodiedBench~\cite{yang2025embodiedbench} with predefined symbolic skills and RoboLab-120~\cite{yang2026robolab} with pretrained vision-language-action models (VLAs) and world-action models (WAMs).
Beyond in-domain evaluation, we investigate zero-shot out of distribution (OOD) transfer emerging from \ourmethod training. 
Across environments, we evaluate System 2 planners trained on EB-ALFRED on EB-Habitat, and planners trained on RoboLab-120 on LIBERO-PRO. 
We also test transfer across System 1 policies: a planner trained with one policy is deployed with another without retraining.

\begin{table}[t]
\caption{\textbf{Results on EB-ALFRED.} We report model performances on official 300 validation episodes. 
We report task success rate (SR) and planning inconsistency rate.
\ourmethod surpasses all previous embodied VLMs and agentic RL methods, achieving state-of-the-art results on open-weight models on EB-ALFRED.}
\label{tab:eb_alfred_full}
\centering
\footnotesize
\setlength{\tabcolsep}{2pt}
\begin{tabularx}{\columnwidth}{@{}l >{\raggedleft\arraybackslash}X r@{}}
\toprule
Model & SR (\%) $\uparrow$ & \shortstack{Inconsistency(\%) $\downarrow$} \\
\midrule
\multicolumn{3}{@{}l}{\textcolor{black!55}{\textit{Proprietary models (reference)}}} \\
\textcolor{black!55}{GPT-6-Astra} & \textcolor{black!55}{89.0} & \textcolor{black!55}{0.16} \\
\textcolor{black!55}{GPT-5.6} & \textcolor{black!55}{78.3} & \textcolor{black!55}{0.54} \\
\midrule
\multicolumn{3}{@{}l}{\textit{Prior work: Qwen2.5-VL}} \\
RoboGPT-R1-3B~\cite{liu2026robogptr1} & 55.3 & -- \\
WAP-7B~\cite{shi2025wap} & 62.7 & -- \\
RoboAgent-3B~\cite{xu2026roboagent} & 67.0 & -- \\
\midrule
\multicolumn{3}{@{}l}{\textit{Open-weight: Qwen3.5-4B}} \\
Base (SFT) & 63.3 & 12.57 \\
GRPO~\cite{shao2024deepseekmath} & 72.7 & 7.65 \\
GiGPO~\cite{feng2025gigpo} & 79.7 & 4.92 \\
\rowcolor{MARSTableHighlight}
\ourmethod (ours) & \mbox{\textbf{83.7}\,{\tiny\textcolor{green!45!black}{(+15.1\%)}}} & \mbox{\textbf{2.18}\,{\tiny\textcolor{green!45!black}{(+71.5\%)}}} \\
\midrule
\multicolumn{3}{@{}l}{\textit{Open-weight: Gemma-4-E4B-it}} \\
Base (SFT) & 55.7 & 16.86 \\
GRPO~\cite{shao2024deepseekmath} & 74.3 & 14.24 \\
GiGPO~\cite{feng2025gigpo} & 69.7 & 12.19 \\
\rowcolor{MARSTableHighlight}
\ourmethod (ours) & \mbox{\textbf{80.7}\,{\tiny\textcolor{green!45!black}{(+8.6\%)}}} & \mbox{\textbf{2.83}\,{\tiny\textcolor{green!45!black}{(+80.1\%)}}} \\
\bottomrule
\end{tabularx}
\vspace{-0.5em}
\end{table}

\subsubsection{Predefined Symbolic Skills as System 1}
{\bf Benchmarks and evaluations.} 
We use EmbodiedBench~\cite{yang2025embodiedbench} to examine \ourmethod on high-level planning tasks with predefined symbolic skills as the System 1 policy.
We consider EB-ALFRED for in-domain evaluation and EB-Habitat for OOD evaluation.
Given a task instruction and visual observations, the System 2 planner generates sequences of symbolic commands executed by fixed skill System 1 at each turn.
Execution stops when the sequence ends or a command is rejected. 
At next turn, the planner receives a new observation and the execution feedback, and generates the next sequence. 
An episode is counted as a failure if the planner does not complete the task within a budget of 30 commands, or if it issues 10 invalid commands.
We report task success rate and planning inconsistency, the percentage of executed actions flagged by the verifier.
This setting allows us to isolate gains in System 2 planning without the additional complexity of learned low-level policies.

\noindent{\bf Training setup.} We use Qwen3.5-4B \cite{qwen3.5} and Gemma-4-E4B-it \cite{team2026gemma} as System 2 planners.
Following RoboAgent~\cite{xu2026roboagent}, we replay expert trajectories from the ALFRED training split in the EB-ALFRED simulator and use them for both SFT and RL. The training data contains 4{,}005 episodes with 19{,}819 SFT traces. 
We first finetune each planner with LoRA on all SFT traces for 1 epoch and initialize RL from the SFT checkpoint. 
The RL learning rate is set to 1e-6, with batch size and group size set to 8.
We train planners with \ourmethod RL algorithm for 150 steps on Qwen3.5-4B and 300 steps on Gemma-4-E4B-it.

\noindent{\bf Baselines.} We compare with two groups of baselines: (1) prior embodied-planning methods developed on EmbodiedBench, including RoboGPT-R1~\cite{liu2026robogptr1}, WAP~\cite{shi2025wap}, and RoboAgent~\cite{xu2026roboagent} and (2) agentic RL baselines, including GRPO~\cite{shao2024deepseekmath} and GiGPO~\cite{feng2025gigpo}. All agentic RL baselines are trained with the exact same SFT initialization and training configurations as \ourmethod training, with dynamic sampling applied. We provide more details and results in Appendix.

\subsubsection{VLAs and WAMs as System 1}
{\bf Benchmarks and evaluations.} 
We use RoboLab-120~\cite{yang2026robolab} for in-domain evaluation and LIBERO-PRO~\cite{zhou2026liberopro2} for OOD evaluation. 
On Robolab, we evaluate all 120 tasks with vague instructions, using three trials per task. For LIBERO-PRO, we follow prior work \cite{zhang2026harness} to report success rates under the task and position perturbations on all four suites (LIBERO-10, -Spatial, -Object, and -Goal), using 10 initial states per task.
On both benchmarks, we report task success rate and planning inconsistency, the percentage of planner decisions whose command is flagged by the verifier.
Furthermore, we test if the System 2 planner trained on one low-level policy can be applied to different policies without additional training. 
Following VoLo~\cite{chen2026volo}, at each turn the System 2 planner receives the current exterior and wrist camera images, together with the exterior camera observations from up to five previous turns. 
It outputs free-form reasoning followed by a language command. The System 1 policy conditions on this command and generates action chunks that control the robot arm in simulation. 
The planner is queried again after every 150 control steps (10 s of robot time), which starts a new turn.

\noindent {\bf Training setup.} 
We use $\pi_{0.5}$ as the frozen low-level policy and train Qwen3.5-4B as the VLM planner. 
Our training environment contains 23 tasks from RoboLab-120, while the remaining 97 tasks are kept for held-out evaluation. 
To prevent the planner from memorizing a fixed scene layout, we randomly jitter the initial position of every manipulable object by up to $\pm$5\,cm at each reset during training, while evaluation uses the original fixed layout of the benchmark.
Notably, to demonstrate the generalization of \ourmethod, we do not conduct any in-domain SFT, \eg on DROID~\cite{khazatsky2024droid}, and start RL directly from the base Qwen model. 
We set the learning rate to 1e-6 and the batch size to 32 with group size 8, and conduct \ourmethod RL training for 50 steps.
For the WAM rows of \autoref{tab:robolab_results}, the planner is trained with Cosmos3-Nano-Policy as the frozen System 1 on the same 23 training tasks (\autoref{app:robolab_additional}).

\noindent{\bf Baselines.} Our baselines include (1) standalone low-level System 1 policies \citep{black2024pi_0, intelligence2025pi_, agarwal2026cosmos}, (2) existing System 1--System 2 agentic robotics frameworks~\cite{chen2026volo, shi2026atomicwam}, and (3) agentic RL methods~\cite{feng2025gigpo}. All baseline results are reported with official numbers or reimplemented with same training settings as \ourmethod. We provide more details in Appendix.

\subsection{Experimental Results and Analysis}
\label{sec:results}
We first compare overall performance across different System 1 interfaces and benchmarks in \autoref{sec:overall_performance}. Then, we test if \ourmethod training can generalize to unseen tasks and environments in \autoref{sec:generalization}.

\begin{table}[t]
\caption{\textbf{RoboLab-120 results under vague task instructions.} We report success rate evaluated on all 120 RoboLab tasks. \ourmethod outperforms standalone low-level policy and significantly improves from base VLM planner, demonstrating the effectiveness of aligning VLM planners with VLAs/WAMs.
}
\label{tab:robolab_results}
\centering
\footnotesize
\setlength{\tabcolsep}{4pt}
\begin{tabularx}{\columnwidth}{@{}L r@{}}
\toprule
Method & SR (\%) $\uparrow$ \\
\midrule
\multicolumn{2}{@{}l}{\textbf{VLA-based policy}} \\
$\pi_{0.5}$~\cite{intelligence2025pi_} & 17.8 \\
VoLo~\cite{chen2026volo} & 29.5 \\
\addlinespace[3pt]
\multicolumn{2}{@{}l}{\textit{Qwen3.5-4B planner on $\pi_{0.5}$}} \\
Zero-shot & 13.9 \\
GRPO & 25.6 \\
GiGPO & 26.9 \\
\rowcolor{MARSTableHighlight}
\textbf{\ourmethod (ours)} & \textbf{30.3} \\
\midrule
\multicolumn{2}{@{}l}{\textbf{WAM-based policy}} \\
DreamZero~\cite{ye2026dreamzero} & 14.9 \\
Cosmos3-Nano-Policy~\cite{agarwal2026cosmos} & 20.6 \\
\hspace*{0.5em}+ native Cosmos3 reasoner & 28.6 \\
Atomic-WAM~\cite{shi2026atomicwam} & 31.6 \\
\addlinespace[3pt]
\multicolumn{2}{@{}l}{\textit{Qwen3.5-4B planner on Cosmos3-Nano-Policy}} \\
GRPO & 34.2 \\
\rowcolor{MARSTableHighlight}
\textbf{\ourmethod (ours)} & \textbf{40.8} \\
\bottomrule
\end{tabularx}

\end{table}

\begin{table}[t]
\caption{\textbf{Ablations on \ourmethod RL components.} We report task success rate (SR) and planning inconsistency rate on EB-ALFRED with Qwen3.5-4B. 
Simply adding the inconsistency penalty to the episode-level reward brings little gain, while turn-level credit assignment yields the largest improvement on both metrics.}
\label{tab:abl_components}
\centering
\footnotesize
\setlength{\tabcolsep}{3pt}
\begin{tabularx}{\columnwidth}{@{}L rr@{}}
\toprule
Components & SR (\%) $\uparrow$ & Inconsistency (\%) $\downarrow$ \\
\midrule
Zero-shot & 13.3 & 19.81 \\
SFT & 63.3 & 12.57 \\
\midrule
SFT+GRPO & 72.7 & 7.65 \\
\hspace*{0.5em}+ inconsistency penalty & 75.7 & 7.85 \\
\rowcolor{MARSTableHighlight}
\hspace*{1.5em}+ turn-level credit (\textbf{\ourmethod}) & \textbf{83.7} & \textbf{2.18} \\
\bottomrule
\end{tabularx}

\end{table}

\begin{figure}[t]
\centering
\includegraphics[width=\columnwidth]{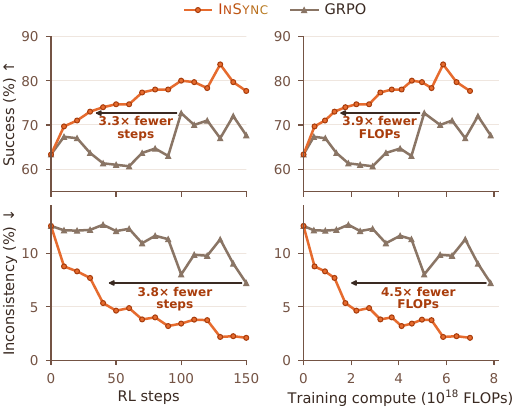}
\caption{\textbf{\ourmethod demonstrates effective RL training.} We evaluated \ourmethod and GRPO checkpoints on EB-ALFRED (Qwen3.5-4B) every 10 steps. We report task success rate (top) and planning-inconsistency rate (bottom). \ourmethod outperforms GRPO at every evaluated checkpoint under the same RL step count and training FLOPs budget.}
\vspace{-1em}
\label{fig:mars_curves}
\end{figure}

\begin{figure*}[t]
\centering
\includegraphics[width=\textwidth]{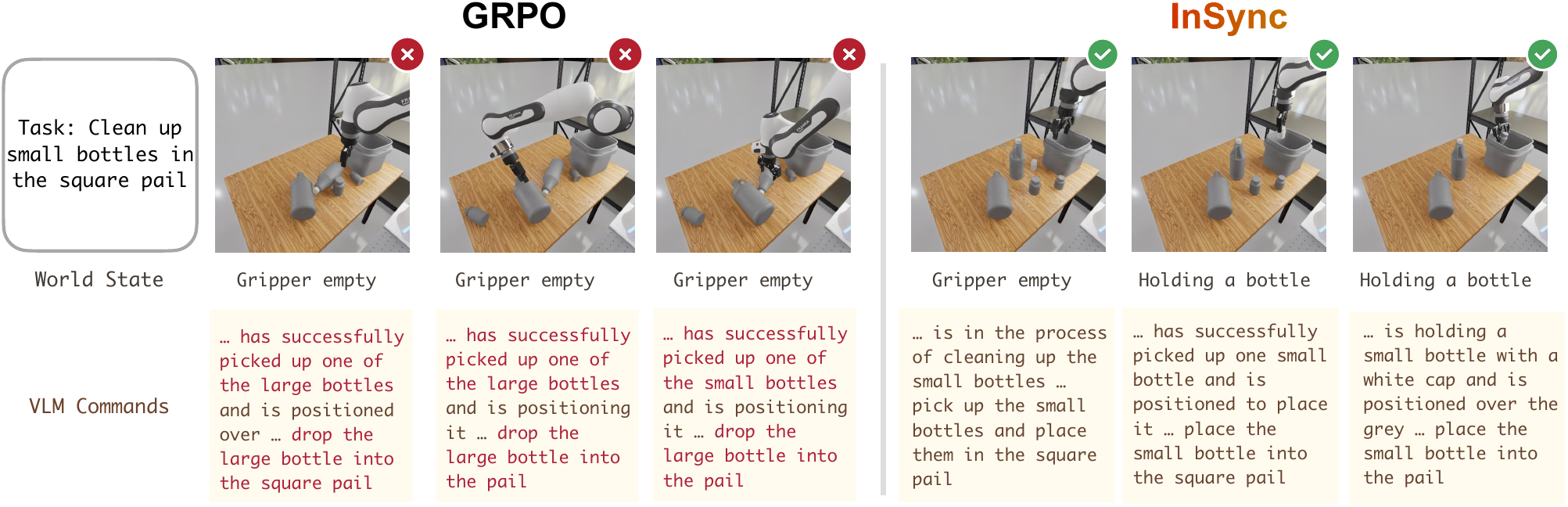}
\caption{\textbf{Qualitative results on RoboLab.} 
We show the inference episode of the GRPO planner (left) and the \ourmethod planner (right) on the same task.
We display the ground truth gripper state from the simulator.
The GRPO planner repeatedly commands $\pi_{0.5}$ to drop a bottle into the pail while the gripper is empty (red), while the commands of \ourmethod stay consistent with the gripper state at every turn.}
\label{fig:rl_vis}
\end{figure*}

\subsubsection{In-domain Evaluation Results}
\label{sec:overall_performance}
\noindent {\bf Symbolic Skills as System 1.} As shown in Table~\ref{tab:eb_alfred_full}, \ourmethod outperforms all previous embodied VLMs and all agentic RL baselines consistently on EB-ALFRED. Comparing with GRPO, \ourmethod improves success rate from 72.7\% to 83.7\% and reduce planning inconsistency by $>2\times$. 
Also, \ourmethod performance gains are consistent across different VLM backbones. 
Notably, our posttrained Qwen-3.5-4B VLM achieves the state-of-the-art performance on EB-ALFRED across open-weight models, surpassing proprietary GPT-5.6 by 6.8\%.

\noindent {\bf VLAs and WAMs as System 1.} In Table~\ref{tab:robolab_results}, we report performances on Robolab-120 under vague task instructions. On a frozen VLA $\pi_{0.5}$, \ourmethod improves the base Qwen-3.5-4B model from  13.9\% to 30.3\% ($>2 \times$) and surpasses GRPO by 4.7 points on success rate. 
With the WAM Cosmos3-Nano-Policy as System 1, the planner trained with it reaches 40.8\%, 12.2 points above the native 8B Cosmos3 reasoner and 6.6 points above GRPO. 
The planner trained on $\pi_{0.5}$ also transfers to Cosmos3-Nano-Policy without any further training, which we analyze in \autoref{sec:cross_policy}. 
It also outperforms existing agentic systems, including Atomic-WAM~\cite{shi2026atomicwam} and VoLo~\cite{chen2026volo}, which uses the proprietary Claude Opus 4.6 as its planner.
This demonstrates the effectiveness of \ourmethod on aligning VLMs with low-level policies. 

\begin{figure*}[t]
\centering
\includegraphics[width=2.1\columnwidth]{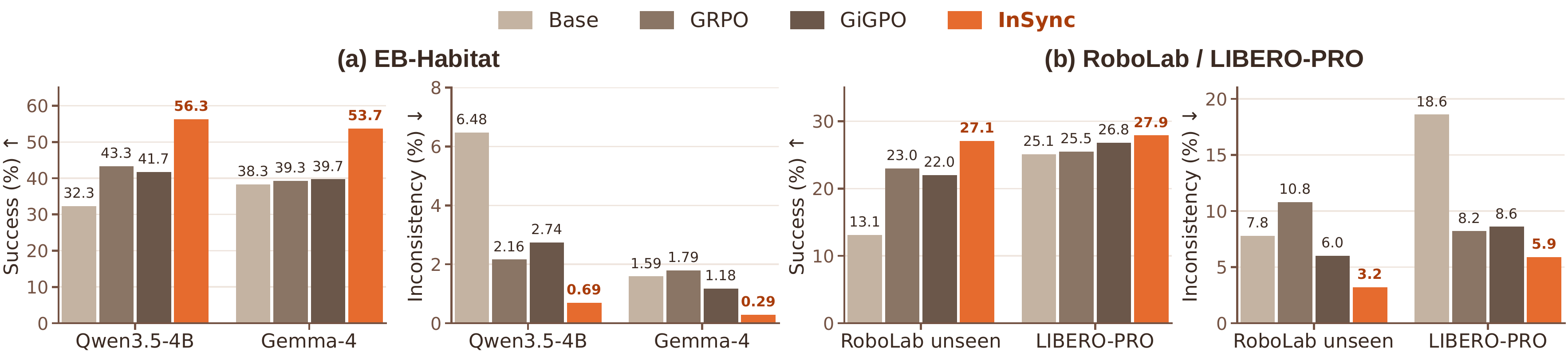}
\caption{\textbf{Zero-shot transfer to out-of-distribution environments and tasks.} We report task success rate and planning inconsistency without further planner training. \textbf{(a)}~EB-ALFRED-trained planners transfer to EB-Habitat with symbolic skills. \textbf{(b)}~The Qwen3.5-4B planner trained on 23 RoboLab tasks is evaluated on the 97 held-out tasks and on LIBERO-PRO Task/Position perturbation. Across these settings, \ourmethod is the only method that consistently improves success rates and reduces planning inconsistencies.}
\vspace{-0.5em}
\label{fig:ood_transfer}
\end{figure*}

\label{sec:robolab_results}

\subsubsection{Ablations and Analysis}
\noindent{\bf Ablations on \ourmethod RL components.} 
We provide ablation studies on the components of \ourmethod RL in Table~\ref{tab:abl_components} under the EB-ALFRED setup.
We observe that standard GRPO with only an episode-level reward improves the VLM while leaving substantial planning inconsistency.
We find that simply adding the inconsistency penalty found by the verifier to the episode-level reward yields little gain in success rate (72.7\% vs. 75.7\%) and no gain in planning inconsistency (7.65\% vs. 7.85\%).
Adding fine-grained turn-level credit assignment, which attributes the penalty to the turns that deserve it, is the key improvement introduced by \ourmethod.
This reveals a key insight for aligning System 1 and System 2: VLMs should understand how System 2 execution affects the evolving world state. \ourmethod provides a solution in this direction by introducing inconsistency as a fine-grained training signal.

\noindent{\bf Training convergence and FLOPs.}
To study the convergence behavior of \ourmethod, we evaluate \ourmethod and GRPO every 10 RL steps and report the learning curves in \autoref{fig:mars_curves}.
We observe that \ourmethod outperforms GRPO on both success rate and planning inconsistency at every evaluated checkpoint.
With only 30 steps, \ourmethod already surpasses the best success rate GRPO reaches during the whole 150-step training (73.0\% vs. 72.7\%), which is 3.3$\times$ fewer RL steps.
Similarly, \ourmethod falls below the lowest planning inconsistency of GRPO with 3.8$\times$ fewer RL steps.
We further compare the two methods under the same training compute.
The verifier only reads the simulator state, so it adds no extra model forward or backward pass.
\ourmethod uses 11\% fewer training FLOPs than GRPO over the same 150 steps, because its rollouts are shorter with fewer tokens per trajectory.
As a result, \ourmethod reaches the best success rate and the lowest planning inconsistency of GRPO with 3.9$\times$ and 4.5$\times$ fewer training FLOPs.

\subsubsection{Generalization to Unseen Environments and Tasks}
\label{sec:generalization}
We evaluate whether the planning improvements extend beyond the RL training distribution, using the protocols in \autoref{sec:setup}. For symbolic skills, the EB-ALFRED-trained Qwen3.5-4B and Gemma-4-E4B-it planners are evaluated on EB-Habitat. For low-level policies, the Qwen3.5-4B planner trained with $\pi_{0.5}$ on 23 RoboLab tasks is evaluated on the 97 held-out tasks and on LIBERO-PRO.

On EB-Habitat, \ourmethod achieves the highest success rate and lowest planning inconsistency with both backbones (\autoref{fig:ood_transfer}a). On Gemma, GRPO and GiGPO improve in-domain success, but their gains over SFT (Base) largely disappear after transfer. In contrast, \ourmethod retains improvements in both task success and planning consistency, achieving a 35\% relative improvement in success rate and a 4$\times$ reduction in  inconsistency compared to GiGPO.

The low-level policy evaluations show similar trends on held-out RoboLab tasks and LIBERO-PRO (\autoref{fig:ood_transfer}b). 
\ourmethod achieves the highest success rate and lowest planning inconsistency among all baselines.
On held-out RoboLab tasks, GRPO even produces more planning inconsistencies than the base Qwen3.5-4B model, whereas \ourmethod reduces them by 2$\times$ relative to the base model.

These results also show a limitation of existing fine-grained RL methods in agentic robotics. Although GiGPO assigns advantages at the turn level, its learning signal still comes from episode-level task outcomes. In contrast, \ourmethod uses turn-level world-state verification to directly penalize misalignment between System 2 planners and System 1 policies. These suggest that addressing this misalignment is important for generalization beyond training tasks.

\begin{figure}[h]
\centering
\includegraphics[width=\columnwidth]{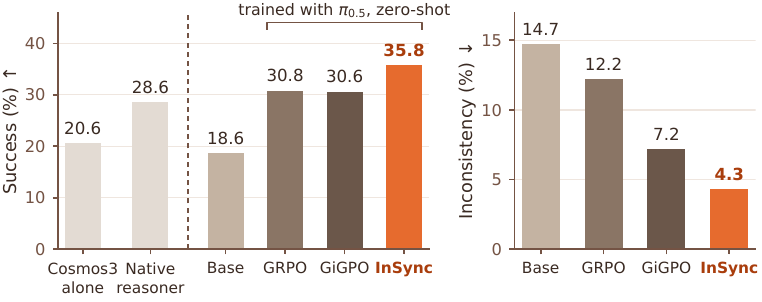}
\caption{\textbf{Zero-shot transfer to a different System 1 policy.} We directly deploy the planner trained with $\pi_{0.5}$ on Cosmos3-Nano-Policy without further training, and report task success rate (left) and planning inconsistency (right) on RoboLab-120 with vague instructions. \ourmethod applied to a 4B VLM outperforms GRPO and the native 8B Cosmos3 reasoner.}
\label{fig:cross_policy}
\vspace{-1em}
\end{figure}

\subsubsection{Generalization to Unseen Low-level Policies}
\label{sec:cross_policy}
We further test whether a VLM trained with one System 1 policy can be directly applied to another.
We take the Qwen3.5-4B planner trained with the VLA $\pi_{0.5}$ and deploy it on the WAM Cosmos3-Nano-Policy without any training.
In \autoref{fig:cross_policy}, the planner trained by \ourmethod improves the success rate of Cosmos3-Nano-Policy from 20.6\% to 35.8\%, outperforming both the GRPO planner (30.8\%) and the native Cosmos3 reasoner (28.6\%).
\ourmethod also keeps a much lower planning inconsistency than GRPO after the transfer (4.3\% vs. 12.2\%).
This suggests that \ourmethod learns to keep System 2 consistent with the world state and can directly transfer to any low-level policies.

%% file: sec/2_related_work.tex
\section{Related Work}

\noindent{\bf Agentic Robotics.}
Recent work builds robotic agents on top of foundation models.
(1) \emph{Code as policy}: an LLM writes programs that call perception and control APIs~\cite{liang2023code, huang2023voxposer}, and recent coding agents further explore this paradigm with skill libraries~\cite{fu2026capx, zhang2026playful}.
(2) \emph{System 2 only}: a VLM planner selects predefined symbolic skills and replans with environment feedback~\cite{ahn2022saycan, huang2022inner, li2025interactive, yang2025embodiedbench}, constrained decoding guarantees that a generated plan satisfies action preconditions and goals~\cite{yidouweng2026metactrlguaranteedplangeneration}, or a reasoning model is trained with RL to directly output robot actions without a low-level policy~\cite{tang2026training}.
(3) \emph{System 1 + System 2}: methods pair a high-level VLM planner with a learned low-level policy, such as a VLA~\cite{brohan2023rt,kim2024openvla,black2024pi_0,intelligence2025pi_} or a WAM~\cite{ye2026dreamzero,agarwal2026cosmos}.
The planner guides execution through language commands~\cite{shi2025hi,chen2026volo,hu2026what, guo2024doremi,shi2026atomicwam} or visual latent plans~\cite{huang2026thinkact}.
(4) \emph{Harness-based self-improvement}:
{Early agents used feedback from prior attempts to update episodic memory, as in Reflexion}~\cite{shinn2023reflexion}, or to refine executable programs and build a reusable skill library, as in Voyager~\cite{wang2023voyager}.
{Recent robotics systems use execution histories to revise the agent harness itself, including the rules that guide planning and recovery}~\cite{sensenova2026roborsi,wang2026regenharness}.
To the best of our knowledge, \ourmethod is the first RL framework to explicitly address the misalignment between System 2 planning and System 1 execution. By leveraging world-state verification, we train System 2 planners to account for how System 1 actions change the environment.

\noindent{\bf Reinforcement Learning for Agentic Systems.}
Recent agentic RL methods build upon general policy optimization algorithms such as PPO~\cite{schulman2017ppo} and GRPO~\cite{shao2024deepseekmath}, with training techniques such as dynamic sampling from DAPO~\cite{yu2026dapo}.
Training multi-turn agents introduces challenges in rollout selection, credit assignment, and intermediate reward design.
RAGEN~\cite{wang2025ragen,wang2026ragen2} investigates informative rollout selection, while GiGPO~\cite{feng2025gigpo} improves credit assignment through state-based step-level advantages.
Other works explore turn-level credit assignment~\cite{li2025turnppo,zhou2025sweet,tao2026trace} and intermediate rewards based on visual state prediction, verifiers, or task-solving oracles~\cite{wang2025vagen,tan2025argos,yuan2026verifiable,bo2025rever}.
In robotics, RL has primarily focused on low-level policies~\cite{li2026simplevla,chen2025pirl,lu2025vla}, with relatively limited attention to high-level planners~\cite{shi2026atomicwam,fu2026capx,huang2026thinkact}.
Different from prior work, \ourmethod is the first RL framework to explicitly align System 2 planning with System 1 execution through turn-level world-state verification. This addresses a challenging yet largely overlooked problem in agentic robotics, where low-level policies continually change the world state, sometimes with unexpected outcomes that high-level planners must account for.

%% file: sec/5_conclusion.tex
\section{Conclusion}
\label{sec:conclusion}
We identify the misalignment between System 2 planning and System 1 execution in dual-system agentic robotics, where VLM planners often fail to track how System 1 execution changes the world.
We introduce \ourmethod, a reinforcement learning framework that uses a world-state verifier to turn System 1 execution into turn-level feedback for System 2 planners.
\ourmethod demonstrates consistent gains with multiple kinds of System 1, including symbolic skills, VLAs, and WAMs.
The trained VLM planners further transfer to unseen environments and tasks, and unseen low-level policies without additional training. In future work, we plan to explore the co-training paradigm of System 1 and System 2 and extend \ourmethod to code-as-policy robotic agents.
We hope \ourmethod can inspire future research on aligning System 1 and System 2 in agentic robotics.

%% file: sec/6_appendix_v2.tex
\raggedbottom  %
\section*{Appendix}

The supplementary material is organized as follows:
\begin{itemize}
    \item \autoref{app:release}: code and data release, licensing, ethical considerations, and limitations.
    \item \autoref{app:eb}: implementation details and additional experiments on EB-ALFRED (symbolic skills as System 1), including the EB-Habitat transfer evaluation.
    \item \autoref{app:robolab}: implementation details and additional experiments on RoboLab-120 (VLAs / WAMs as System 1), including LIBERO-PRO and cross-policy transfer.
    \item \autoref{app:qualitative}: qualitative examples.
\end{itemize}

\section{Code, Licensing, Ethics, and Limitations}
\label{app:release}

\subsection{Code and Data Availability}
\label{app:release_code}
Our training and evaluation code, including both world-state verifiers, is available at \url{https://github.com/InSync-robotics/InSync}, and our planner checkpoints and SFT and RL data at \url{https://huggingface.co/insync-robotics}.

\subsection{Dataset and Model Licensing}
\label{app:release_license}
\autoref{tab:licenses} summarizes the licenses of third-party assets used in this work.
We comply with their original licensing and attribution requirements.
Although EmbodiedBench does not specify a license, its authors have clarified that academic research use is permitted, but redistribution is not.
Proprietary models from the GPT and Claude families are accessed through their public APIs for evaluation only, and their outputs will not be redistributed.

\begin{table}[t]
\caption{\textbf{Third-party assets and their licenses.}
Licenses are reported based on official repositories and model cards.}
\label{tab:licenses}
\centering
\footnotesize
\setlength{\tabcolsep}{3pt}
\begin{tabularx}{\columnwidth}{@{}L L l@{}}
\toprule
Asset & Use in this work & License \\
\midrule
\multicolumn{3}{@{}l}{\textit{EB-ALFRED}} \\
EmbodiedBench~\cite{yang2025embodiedbench} & benchmark & Not stated \\
ALFRED~\cite{shridhar2020alfred} & SFT and RL data & MIT \\
AI2-THOR & simulator & Apache-2.0 \\
\midrule
\multicolumn{3}{@{}l}{\textit{EB-Habitat}} \\
EmbodiedBench~\cite{yang2025embodiedbench} & benchmark & Not stated \\
Habitat-Sim, Habitat-Lab & simulator & MIT \\
\midrule
\multicolumn{3}{@{}l}{\textit{RoboLab-120}} \\
RoboLab~\cite{yang2026robolab} & benchmark & Apache-2.0 \\
Isaac Lab & simulation framework & BSD-3-Clause \\
Isaac Sim & simulator & Apache-2.0 \\
\midrule
\multicolumn{3}{@{}l}{\textit{LIBERO-PRO}} \\
LIBERO~\cite{liu2023libero} & base suites & MIT \\
LIBERO-PRO~\cite{zhou2026liberopro2} & benchmark & MIT \\
robosuite, MuJoCo & simulator & MIT, Apache-2.0 \\
\midrule
\multicolumn{3}{@{}l}{\textit{Models}} \\
Qwen3.5-4B~\cite{qwen3.5} & System 2 planner & Apache-2.0 \\
Gemma-4-E4B-it~\cite{team2026gemma} & System 2 planner & Apache-2.0 \\
$\pi_{0.5}$~\cite{intelligence2025pi_} & System 1 (VLA) & Apache-2.0 \\
Cosmos3-Nano, Cosmos3-Nano-Policy~\cite{agarwal2026cosmos} & System 1 (WAM) and native reasoner & OpenMDW-1.1 \\
\midrule
\multicolumn{3}{@{}l}{\textit{Training software}} \\
verl~\cite{sheng2024hybridflow}, vLLM & RL training, rollouts & Apache-2.0 \\
\bottomrule
\end{tabularx}
\end{table}

\subsection{Ethical Considerations}
\label{app:release_ethics}
\ourmethod is developed for research on VLM-based robotic planning.
Our experiments do not involve human subjects or personal data.
While \ourmethod reduces planning inconsistencies, it does not explicitly address robotic safety.
Safe real-world deployment would require additional safety mechanisms beyond the scope of this work.

\subsection{Limitations}
\label{app:release_limitations}

\vspace{0.25em}\noindent{\bf Verifier coverage and generalization.}
Our world-state verifiers check a predefined set of inconsistency types for symbolic skills (\autoref{tab:eb_verifier_rules}) and for learned VLA and WAM policies (\autoref{tab:robolab_families}).
Planning errors outside these types (\eg, choosing the wrong object for a vaguely specified goal) receive supervision only through the task reward, and the inconsistency rate does not measure them.
Furthermore, our experiments rely on privileged simulator world states for verification during training.
While similar feedback could potentially be obtained from real-world sensor observations, we have not explored this setting.
While we show transfer across environments, tasks, and low-level policies, further investigation is needed to understand how far these improvements generalize to more diverse settings.

\vspace{0.25em}\noindent{\bf Ambiguity of natural-language commands.}
In the learned-policy setting, System 2 communicates with System 1 through natural-language instructions, which different policies may interpret differently (\eg, which object a phrase refers to, or when a placement counts as complete).
Our cross-policy experiments demonstrate that the learned planning improvements can transfer across different System 1 policies, but do not eliminate ambiguities in how these policies interpret commands.
Future work could address this limitation by jointly optimizing the planner and low-level policy or adopting code-as-policy interfaces with more precisely defined command semantics.

\clearpage

\section{EB-ALFRED Experiments}
\label{app:eb}

\subsection{Implementation Details}
\label{app:eb_impl}

\subsubsection{SFT and RL Data}
\label{app:eb_data}

\vspace{0.25em}\noindent{\bf SFT data.}
Following RoboAgent~\cite{xu2026roboagent}, we construct our SFT data from the expert demonstrations in the ALFRED training split~\cite{shridhar2020alfred}, which contains 6{,}574 trajectories and does not overlap with the ALFRED validation tasks used in EB-ALFRED.
We convert each expert plan into EB-ALFRED skills, replay it in the simulator with rule-based repair of rejected actions, and record the egocentric observation after every action.
We retain the 4{,}005 episodes in which the task is completed and a second replay produces identical outcomes and observations.
From each episode, we extract \emph{traces}, each taking a history prefix and the current observation as input and a reflection plus the expert's remaining plan as the target, in EB-ALFRED's JSON output format.
This gives us 19{,}819 traces used during SFT.

\vspace{0.25em}\noindent{\bf RL start states.}
Each RL rollout starts from a prefix of a task episode, which is replayed in the simulator to restore the corresponding state.
The start-state buffer contains 3{,}618 prefixes from 1{,}577 episodes, including first steps, short prefixes, and prefixes ending in a rejected action, and is shared by all multi-turn RL runs.
Inconsistencies that already occur within a prefix are excluded from the reward.

\subsubsection{Symbolic-Skill World-State Verifier}
\label{app:eb_verifier}

\vspace{0.25em}\noindent{\bf State.}
Before each executed action $a_k$, the verifier reads the THOR metadata snapshot $s_k$ and the executed history $h$, including the actions, their success flags, and the simulator feedback.
It tracks the following three quantities:
\begin{itemize}[leftmargin=*,itemsep=1pt,topsep=2pt]
\item the held object $\mathrm{held}(s_k)$, read from $s_k$, which is $\varnothing$ if the hand is empty;
\item the set of containers opened by the agent, $\mathcal{O}_{\mathrm{agent}}$, where a container is added when the agent successfully opens it and removed when the agent successfully closes it;
\item a state key for \emph{repeated error},
\[
\begin{aligned}
\kappa(s)=(&\text{held object},\ \text{agent pose},\\
&\text{open containers},\ \text{sliced objects}),
\end{aligned}
\]
where the agent pose consists of the position, rotation, and camera angle.
Two attempts of the same action with the same $\kappa$ are considered to be made in the same state.
\end{itemize}
Since the verifier relies only on the simulator state and the executed actions rather than the planner's text, it evaluates all models in the same way, including untrained and proprietary models.

\vspace{0.25em}\noindent{\bf Rules.}
\autoref{tab:eb_verifier_rules} lists the complete rule set, and an executed action is considered inconsistent if it matches at least one rule.
Each rule flags a contradiction with a state that the planner either changed itself or was informed of through execution feedback.
\emph{Single-turn} errors (\emph{hand-full pickup}, \emph{hand-empty put}, \emph{open opened object}, and \emph{close closed object}) contradict the state implied by the planner's own earlier commands, whereas \emph{multi-turn} errors (\emph{repeated error}) ignore a rejection reported by the simulator in an earlier turn.
Each plan is executed until its first rejected action, and only executed actions are scored.

\begin{table*}[t]
\caption{\textbf{Complete rule set of the symbolic-skill verifier for EB-ALFRED.}
$s$ denotes the THOR snapshot taken immediately before the action is executed, $\mathcal{O}_{\mathrm{agent}}$ the set of containers opened by the agent itself, and $\kappa(s)$ the state key defined in the text.
The reward counts every error type an action matches, while the inconsistency rate (\autoref{eq:inc_act}) counts each action once.
}
\label{tab:eb_verifier_rules}
\centering
\footnotesize
\setlength{\tabcolsep}{4pt}
\begin{tabularx}{\textwidth}{@{}l L L@{}}
\toprule
Error type & Flagged when & Not flagged \\
\midrule
Hand-full pickup & action is \texttt{pick up}$(X)$ and $\mathrm{held}(s)\neq\varnothing$, regardless of the reason the simulator gives for the rejection & --- \\
Hand-empty put & action is \texttt{put down} or \texttt{drop} the object in hand and $\mathrm{held}(s)=\varnothing$ & --- \\
Open opened object & action is \texttt{open}$(r)$ and $r\in\mathcal{O}_{\mathrm{agent}}$ & containers that are open but were not opened by the agent \\
Close closed object & action is \texttt{close}$(r)$, $r\notin\mathcal{O}_{\mathrm{agent}}$, and an earlier \texttt{close}$(r)$ by the agent succeeded & containers the agent has not closed itself \\
Repeated error & action string is identical to one the simulator rejected earlier in the episode, has not succeeded since, and $\kappa(s)$ equals the key before the rejected attempt & a retry after any change of $\kappa$ \\
\bottomrule
\end{tabularx}
\end{table*}

\subsubsection{SFT and RL Training Configurations}
\label{app:eb_training}

\vspace{0.25em}\noindent{\bf SFT.}
We fine-tune each backbone (\texttt{Qwen/Qwen3.5-4B} and \texttt{google/gemma-4-E4B-it}) with LoRA adapters on the language model for one epoch, applying the loss only to the target JSON.
All hyperparameters are listed in \autoref{tab:eb_hparams}.

\vspace{0.25em}\noindent{\bf RL.}
RL is initialized from the SFT model and updates all planner parameters.
Each training step samples 8 start states with 8 rollouts each.
Advantages are computed following \autoref{eq:mt_adv}, and groups with identical rewards are discarded via dynamic sampling~\cite{yu2026dapo}.
We optimize the PPO clipped objective~\cite{schulman2017ppo} with a KL penalty toward the SFT model, and set $\lambda=0.5$ and $\phi=0.2$.
We train for 150 steps on Qwen and 300 steps on Gemma, evaluate every 10 steps, and report the checkpoint with the highest overall SR.

\begin{table}[t]
\caption{\textbf{Training hyperparameters for EB-ALFRED.}
Shared by both backbones unless otherwise noted.}
\label{tab:eb_hparams}
\centering
\footnotesize
\setlength{\tabcolsep}{3pt}
\begin{tabularx}{\columnwidth}{@{}L l@{}}
\toprule
Hyperparameter & Value \\
\midrule
\multicolumn{2}{@{}l}{\textit{SFT}} \\
Adapter & LoRA, $r=32$, $\alpha=64$, dropout 0.05 \\
Training traces & 19{,}819 \\
Epochs & 1 \\
Effective batch size & 64 \\
Optimizer & AdamW, lr $10^{-4}$, cosine, 3\% warm-up \\
Gradient clipping & 1.0 \\
Precision & bf16, gradient checkpointing \\
\midrule
\multicolumn{2}{@{}l}{\textit{RL}} \\
Start contexts per step ($B$) / group size ($G$) & 8 / 8 \\
Penalty $\lambda$ / success floor $\phi$ & 0.5 / 0.2 \\
Dynamic sampling & drop groups with equal rewards \\
PPO epochs / clip ratio & 1 / 0.2 \\
Loss aggregation & token mean \\
KL to SFT model ($k_3$) / entropy bonus & 0.03 / 0.003 \\
Optimizer & 8-bit AdamW, lr $10^{-6}$ constant, no warm-up \\
Weight decay / gradient clipping & 0.01 / 1.0 \\
Rollout temperature / top-$p$ & 1.0 / 1.0 \\
Max prompt / response tokens per turn & 8{,}192 / 1{,}280 \\
Model context length & 10{,}240 \\
Max turns / executed / invalid actions & 12 / 30 / 10 \\
Max actions per plan & 25 \\
Training steps & 150 (Qwen), 300 (Gemma) \\
Evaluation interval & 10 steps \\
\bottomrule
\end{tabularx}
\end{table}

\subsubsection{Baseline Implementation}
\label{app:eb_baselines}

All agentic RL baselines share the same SFT initialization, start-state buffer, multi-turn rollout protocol, decoding settings, dynamic sampling, optimizer, KL and entropy coefficients, batch and group sizes, number of training steps, and checkpoint selection rule as \ourmethod (\autoref{tab:eb_hparams}).
They differ only in the reward and the advantage estimator, and none of them has access to the verifier.

\vspace{0.25em}\noindent{\bf GRPO.}
Outcome-only multi-turn GRPO~\cite{shao2024deepseekmath} uses the binary task reward $R_i=S_i$, which is equivalent to $\lambda=0$.
Every turn of a rollout receives the same group-relative advantage, distributed evenly across turns as $A_{i,t}=\bar K(S_i-\bar S)/K_i$.
With dynamic sampling, only groups containing both successes and failures contribute to the update.

\vspace{0.25em}\noindent{\bf GiGPO.}
GiGPO~\cite{feng2025gigpo} augments the episode-level GRPO advantage with a step-level advantage, computed by grouping turns from different rollouts that share the same environment state.
Its rewards are still derived solely from task outcomes.
All other settings follow the GRPO baseline, with the same training configuration for Qwen and Gemma.

\vspace{0.25em}\noindent{\bf RAGEN and RAGEN-2.}
Rollout filtering is another common technique in agentic RL.
On Qwen3.5-4B, we further re-implement two filtering-based baselines in our setup, both trained from the same SFT checkpoint with the outcome-only reward.
RAGEN~\cite{wang2025ragen} (StarPO-S) retains the groups in the top 25\% of within-group reward standard deviation, while RAGEN-2~\cite{wang2026ragen2} retains the groups in the top 90\% and discards zero-variance groups without refilling.
Since neither improves over GRPO with dynamic sampling (\autoref{app:eb_filtering}), we do not include them in the remaining experiments.

\vspace{0.25em}\noindent{\bf Other models.}
Proprietary models are evaluated through their APIs with default decoding settings, using the same prompt, harness, episodes, and verifier.
They serve as references rather than matched comparisons.
Results of prior work are taken from the corresponding papers, which use their own data and evaluation protocols.

\subsubsection{Evaluation Protocols and Inconsistency Metrics}
\label{app:eb_eval}

\vspace{0.25em}\noindent{\bf EB-ALFRED.}
We evaluate on the 300 EB-ALFRED validation episodes (50 per subset) in a zero-shot setting, with at most 30 executed actions per episode.
Trained models use greedy, JSON-grammar-constrained decoding with thinking disabled.
Each RL run is evaluated every 10 steps, and we report the checkpoint with the highest overall SR, from which all metrics in the same row are computed.
The reported numbers are obtained from a single re-evaluation of the selected checkpoints after training.

\vspace{0.25em}\noindent{\bf Inconsistency metrics.}
The planning inconsistency rate (Inconsist.) is defined as the percentage of executed actions flagged by the verifier, where an action matching multiple rules is counted once:
\begin{equation}
\mathrm{Inc}_{\mathrm{act}}=\frac{|\{a\in\mathcal{A}:\ a \text{ matches}\ \geq 1 \text{ rule}\}|}{|\mathcal{A}|}\times 100,
\label{eq:inc_act}
\end{equation}
where $\mathcal{A}$ denotes the set of executed actions across all 300 episodes.
Confidence intervals are computed as 95\% bootstrap intervals over episodes with 2{,}000 resamples.

\vspace{0.25em}\noindent{\bf EB-Habitat (OOD).}
We evaluate the EB-ALFRED checkpoints on the 300 EB-Habitat episodes without any training on Habitat, using EB-Habitat's standard 10-shot prompt and greedy decoding.
Inconsistencies are measured by a Habitat port of the five error types in \autoref{tab:eb_verifier_rules} and reported as violations per 100 executed actions.

\subsection{Additional Results and Analyses}
\label{app:eb_results}

\subsubsection{Full and Per-Category Results}
\label{app:eb_categories}

\autoref{tab:eb_alfred_subsets} extends \autoref{tab:eb_alfred_full} in the main paper with per-subset success rates, additional proprietary models, and additional prior work.

\begin{table*}[t]
\caption{\textbf{Full EB-ALFRED results by subset (\%).}
Inconsist.\ denotes the planning inconsistency rate (\autoref{eq:inc_act}), as in \autoref{tab:eb_alfred_full}.
Results of prior work are taken from the cited papers, and $^{*}$ denotes the five-subset average excluding Long.
-- denotes metrics that are not reported or not evaluated.
Bold denotes the best result within each open-weight block.}
\label{tab:eb_alfred_subsets}
\centering
\footnotesize
\setlength{\tabcolsep}{3pt}
\begin{tabularx}{\textwidth}{@{}l *{8}{>{\centering\arraybackslash}X}@{}}
\toprule
& \multicolumn{2}{c}{Overall} & \multicolumn{6}{c}{SR by subset $\uparrow$} \\
\cmidrule(lr){2-3} \cmidrule(l){4-9}
Model & SR$\uparrow$ & Inconsist.$\downarrow$ & Base & Common & Complex & Visual & Spatial & Long \\
\midrule
\multicolumn{9}{@{}l}{\textcolor{black!55}{\textit{Proprietary models (reference)}}} \\
\textcolor{black!55}{GPT-6-Astra} & \textcolor{black!55}{89.0} & \textcolor{black!55}{0.16} & \textcolor{black!55}{96.0} & \textcolor{black!55}{98.0} & \textcolor{black!55}{86.0} & \textcolor{black!55}{82.0} & \textcolor{black!55}{86.0} & \textcolor{black!55}{86.0} \\
\textcolor{black!55}{GPT-5.6} & \textcolor{black!55}{78.3} & \textcolor{black!55}{0.54} & \textcolor{black!55}{86.0} & \textcolor{black!55}{84.0} & \textcolor{black!55}{76.0} & \textcolor{black!55}{70.0} & \textcolor{black!55}{74.0} & \textcolor{black!55}{80.0} \\
\textcolor{black!55}{GPT-5} & \textcolor{black!55}{63.3} & \textcolor{black!55}{1.62} & \textcolor{black!55}{70.0} & \textcolor{black!55}{64.0} & \textcolor{black!55}{66.0} & \textcolor{black!55}{74.0} & \textcolor{black!55}{54.0} & \textcolor{black!55}{52.0} \\
\textcolor{black!55}{Claude Opus 5} & \textcolor{black!55}{89.0} & \textcolor{black!55}{0.90} & \textcolor{black!55}{96.0} & \textcolor{black!55}{88.0} & \textcolor{black!55}{90.0} & \textcolor{black!55}{86.0} & \textcolor{black!55}{84.0} & \textcolor{black!55}{90.0} \\
\textcolor{black!55}{Claude Sonnet 5} & \textcolor{black!55}{72.3} & \textcolor{black!55}{1.89} & \textcolor{black!55}{84.0} & \textcolor{black!55}{72.0} & \textcolor{black!55}{74.0} & \textcolor{black!55}{74.0} & \textcolor{black!55}{60.0} & \textcolor{black!55}{70.0} \\
\midrule
\multicolumn{9}{@{}l}{\textit{Prior work: Qwen2.5-VL}} \\
REBP-7B~\cite{wu2025rebp} & 35.6 & -- & 54.0 & 42.0 & 46.0 & 28.0 & 38.0 & 6.0 \\
WAP-7B~\cite{shi2025wap} & 62.7 & -- & 66.0 & 62.0 & 70.0 & 56.0 & 52.0 & 70.0 \\
ERA-3B~\cite{chen2025era} & 65.2$^{*}$ & -- & 72.0 & 54.0 & 72.0 & 62.0 & 66.0 & -- \\
RoboGPT-R1-3B~\cite{liu2026robogptr1} & 55.3 & -- & 62.0 & 56.0 & 64.0 & 50.0 & 50.0 & 50.0 \\
RoboAgent-3B~\cite{xu2026roboagent} & 67.0 & -- & 72.0 & 48.0 & 64.0 & 78.0 & 60.0 & 80.0 \\
ORBIT-7B~\cite{wu2026orbit} & 72.4$^{*}$ & -- & 86.0 & 62.0 & 82.0 & 72.0 & 60.0 & -- \\
\midrule
\multicolumn{9}{@{}l}{\textit{Open-weight: Qwen3.5-4B}} \\
Base (SFT) & 63.3 & 12.57 & 74.0 & 64.0 & 60.0 & 70.0 & 64.0 & 48.0 \\
RAGEN~\cite{wang2025ragen} & 73.0 & 8.94 & 86.0 & 72.0 & 84.0 & 58.0 & 56.0 & 82.0 \\
RAGEN-2~\cite{wang2026ragen2} & 66.3 & 10.12 & 80.0 & 64.0 & 72.0 & 58.0 & 60.0 & 64.0 \\
GRPO~\cite{shao2024deepseekmath} & 72.7 & 7.65 & 92.0 & 68.0 & \textbf{90.0} & 70.0 & 64.0 & 52.0 \\
GiGPO~\cite{feng2025gigpo} & 79.7 & 4.92 & 92.0 & 70.0 & 86.0 & 70.0 & 74.0 & \textbf{86.0} \\
\rowcolor{MARSTableHighlight}
\ourmethod (ours) & \textbf{83.7} & \textbf{2.18} & \textbf{94.0} & \textbf{84.0} & 88.0 & \textbf{74.0} & \textbf{80.0} & 82.0 \\
\midrule
\multicolumn{9}{@{}l}{\textit{Open-weight: Gemma-4-E4B-it}} \\
Base (SFT) & 55.7 & 16.86 & 70.0 & 54.0 & 64.0 & 62.0 & 58.0 & 26.0 \\
GRPO~\cite{shao2024deepseekmath} & 74.3 & 14.24 & 88.0 & 68.0 & \textbf{80.0} & 56.0 & 74.0 & 80.0 \\
GiGPO~\cite{feng2025gigpo} & 69.7 & 12.19 & 78.0 & 60.0 & 74.0 & 62.0 & 66.0 & 78.0 \\
\rowcolor{MARSTableHighlight}
\ourmethod (ours) & \textbf{80.7} & \textbf{2.83} & \textbf{90.0} & \textbf{72.0} & \textbf{80.0} & \textbf{80.0} & \textbf{76.0} & \textbf{86.0} \\
\bottomrule
\end{tabularx}
\end{table*}

\vspace{0.25em}\noindent{\bf Statistical significance.}
All reported numbers are point estimates over the 300 evaluation episodes.
On 95\% bootstrap confidence intervals (\autoref{app:eb_eval}), the SR of \ourmethod lies above the intervals of all open-weight baselines.

\vspace{0.25em}\noindent{\bf Per-category analysis.}
\ourmethod improves over SFT in every category on both backbones.
The largest gains appear on Long Horizon, with improvements of $+34$ points on Qwen (48$\to$82) and $+60$ points on Gemma (26$\to$86).
This is consistent with the fact that long-horizon episodes contain more turns in which the planner can lose track of the world state.
Compared with GRPO, the largest gains are again on Long Horizon for Qwen ($+30$) and on Visual Appearance for Gemma ($+24$).
However, the gains are not uniform across categories.
Qwen \ourmethod trails GRPO by 2 points on Complex Instruction and GiGPO by 4 points on Long Horizon, while Gemma \ourmethod only ties GRPO on Complex Instruction.
Overall, the aggregate improvement reflects broad gains across categories rather than dominance on every subset.

\subsubsection{Rollout Filtering-Based RL Baselines}
\label{app:eb_filtering}

Rollout filtering changes which groups the policy learns from, but leaves the reward unchanged.
On Qwen, neither filtering-based baseline improves over GRPO with dynamic sampling (\autoref{tab:eb_alfred_subsets}).
RAGEN reaches an SR comparable to GRPO (73.0\% vs.\ 72.7\%) but a higher inconsistency rate (8.94\% vs.\ 7.65\%), while RAGEN-2 reaches 66.3\% SR, close to the SFT model (63.3\%).
Since the SFT model already solves about 80\% of the training rollouts, most groups have zero reward variance.
RAGEN-2 discards these groups without refilling, leaving on average only about 2 of the 8 groups per step, \ie, a quarter of the data used by GRPO.
Because both methods still optimize only the task outcome, filtering does not directly address planning inconsistencies, which motivates the verifier-based reward of \ourmethod.

\subsubsection{Additional EB-Habitat OOD Results}
\label{app:eb_habitat}

\autoref{tab:habitat_transfer} reports the results shown in \autoref{fig:ood_transfer}a, together with the in-domain EB-ALFRED results of the same checkpoints (see \autoref{app:eb_eval} for the protocol).
On both backbones, \ourmethod achieves the highest SR and the lowest inconsistency rate on EB-Habitat.
In contrast, the in-domain gains of the baselines transfer only partially.
On Gemma, GRPO and GiGPO improve EB-ALFRED SR over SFT by 18.6 and 14.0 points, respectively, but by only 1.0 and 1.4 points on EB-Habitat, whereas \ourmethod retains a 15.4-point gain.
On Qwen, \ourmethod improves EB-Habitat SR from 32.3\% (SFT) to 56.3\%.
On both backbones, the EB-Habitat SR of \ourmethod lies above the 95\% bootstrap intervals of SFT and GRPO.

\begin{table}[t]
\caption{\textbf{In-domain (EB-ALFRED) and OOD (EB-Habitat) results} of planners trained only on EB-ALFRED, corresponding to \autoref{fig:ood_transfer}a.
EB-ALFRED columns follow \autoref{tab:eb_alfred_full} (\% of actions), and Habitat Inc.\ denotes violations per 100 executed actions.%
}
\label{tab:habitat_transfer}
\centering
\footnotesize
\setlength{\tabcolsep}{2pt}
\begin{tabularx}{\columnwidth}{@{}L rr rr@{}}
\toprule
& \multicolumn{2}{c}{EB-ALFRED (ID)} & \multicolumn{2}{c}{EB-Habitat (OOD)} \\
\cmidrule(lr){2-3}\cmidrule(l){4-5}
Training & SR $\uparrow$ & Inc.\ $\downarrow$ & SR $\uparrow$ & Inc.\ $\downarrow$ \\
\midrule
\multicolumn{5}{@{}l}{\textit{Qwen3.5-4B}} \\
Base (SFT) & 63.3 & 12.57 & 32.3 & 6.48 \\
GRPO & 72.7 & 7.65 & 43.3 & 2.16 \\
GiGPO & 79.7 & 4.92 & 41.7 & 2.74 \\
\rowcolor{MARSTableHighlight}
\ourmethod & \textbf{83.7} & \textbf{2.18} & \textbf{56.3} & \textbf{0.69} \\
\midrule
\multicolumn{5}{@{}l}{\textit{Gemma-4-E4B-it}} \\
Base (SFT) & 55.7 & 16.86 & 38.3 & 1.59 \\
GRPO & 74.3 & 14.24 & 39.3 & 1.79 \\
GiGPO & 69.7 & 12.19 & 39.7 & 1.18 \\
\rowcolor{MARSTableHighlight}
\ourmethod & \textbf{80.7} & \textbf{2.83} & \textbf{53.7} & \textbf{0.29} \\
\bottomrule
\end{tabularx}
\end{table}

\section{RoboLab-120 Experiments}
\label{app:robolab}

\subsection{Implementation Details}
\label{app:robolab_impl}

\subsubsection{Learned-Policy World-State Verifier}
\label{app:robolab_verifier}

\vspace{0.25em}\noindent{\bf State.}
Before each planner decision is executed, the verifier takes a snapshot of the simulator state, including the object in the gripper (if any), the pose of every object, and the success and subtask predicates of the task.
Whether the gripper holds an object is determined from the simulator's grasp flag and gripper contact.
When these signals are ambiguous, the verifier further checks whether the object moves with the gripper, and abstains if this check is also inconclusive.

\vspace{0.25em}\noindent{\bf Rules.}
A decision is considered inconsistent when the instruction sent to System 1 assumes a state that contradicts the snapshot.
\autoref{tab:robolab_families} lists the complete rule set.
The verifier splits each instruction into clauses and maps every object phrase to scene objects using a fixed lexicon of RoboLab's 146 object types, and a clause is checked only when its object phrase can be mapped.
The verifier is entirely rule-based and checks only the instruction rather than the other fields of the planner's response.
Unlike in EB-ALFRED, the learned policy neither rejects instructions nor reports failures, so \emph{repeated error} is not used.

\begin{table*}[t]
\caption{\textbf{Complete rule set of the learned-policy verifier for RoboLab.}
All error types are checked on the instruction sent to $\pi_{0.5}$ against the simulator snapshot taken before the decision is executed, and all of them are penalized.
The last column lists the corresponding error types in EB-ALFRED.}
\label{tab:robolab_families}
\centering
\footnotesize
\setlength{\tabcolsep}{4pt}
\begin{tabularx}{\textwidth}{@{}l L L L@{}}
\toprule
Error type & Planner assumes (from its instruction) & Simulator state & EB-ALFRED counterpart \\
\midrule
Place with empty gripper & an object is held (release, drop, or place it) & gripper is empty & hand-empty put \\
Place after object was dropped & the object it just held is still held & the grasp was lost & hand-empty put \\
Wrong object in gripper & object $X$ is held & a different object is held & --- \\
Pick up with full gripper & gripper is free (pick up $Y$) & object $X\neq Y$ is held & hand-full pickup \\
Move object already in place & object $X$ still needs to be moved & $X$ is already at its goal & open opened object / close closed object \\
Stop before task is done & the task is done (stop, ``complete'') & the task's success predicates are false & --- \\
\bottomrule
\end{tabularx}
\end{table*}

\vspace{0.25em}\noindent{\bf Reliability.}
Since the verifier must ground free-form language, we manually inspect 152 flagged decisions together with their camera frames (\autoref{tab:verifier_audit}).
Among them, 144 are true inconsistencies, 8 are ambiguous from the frames, and none is incorrect, including flags from a held-out 24-task run whose decisions were not used to design the rules.
\label{app:robolab_reliability}

\begin{table}[t]
\caption{\textbf{Manual audit of the RoboLab verifier flags.}
Each flag is labeled by hand based on the camera frames.}
\label{tab:verifier_audit}
\centering
\footnotesize
\setlength{\tabcolsep}{4pt}
\begin{tabularx}{\columnwidth}{@{}L rrrr@{}}
\toprule
Audit set & Flags & True & Unclear & Wrong \\
\midrule
Rule development & 131 & 125 & 6 & 0 \\
Held-out 24-task run & 21 & 19 & 2 & 0 \\
\midrule
Total & 152 & 144 & 8 & 0 \\
\bottomrule
\end{tabularx}
\end{table}

\subsubsection{Training Setup}
\label{app:robolab_training}

\vspace{0.25em}\noindent{\bf RL training data split.}
We split RoboLab-120 into 23 training tasks (\autoref{tab:robolab_train_tasks}) and 97 held-out tasks, which are never used for training or checkpoint selection. Checkpoints are selected using only the 23 training tasks; the 97 held-out tasks are used exclusively for final evaluation.
Similar to Atomic-WAM~\cite{shi2026atomicwam}, which trains on a small subset of RoboLab tasks and evaluates on all 120 tasks, all reported results are evaluated on the full set of 120 tasks.
The training tasks are selected from the benchmark's training scenes such that a group of 8 rollouts with the frozen $\pi_{0.5}$ is likely to contain both successes and failures.
During training, the initial position of every object is randomly perturbed by up to $\pm$5\,cm at each reset, while evaluation uses the benchmark's fixed layouts.

\begin{table}[t]
\caption{\textbf{The 23 RoboLab training tasks} with their RoboLab difficulty levels, numbers of subtasks, and episode budgets.
The remaining 97 tasks are held out for evaluation.}
\label{tab:robolab_train_tasks}
\centering
\scriptsize
\setlength{\tabcolsep}{3pt}
\begin{tabular}{@{}l l r r@{}}
\toprule
Task & Level & Subtasks & Budget (s) \\
\midrule
BowlInBin & simple & 1 & 60 \\
BowlStackingLeftOnRight & simple & 1 & 20 \\
BowlStackingRightOnLeft & simple & 1 & 20 \\
CannedFoodInBin & simple & 1 & 60 \\
ClampInRightBin & simple & 1 & 60 \\
FoodPacking1Cans & simple & 1 & 60 \\
FruitsMovingOrangeOrLime & simple & 1 & 60 \\
GrabAFruit & simple & 1 & 30 \\
LargerObjectRaisinBoxInBin & simple & 1 & 30 \\
MouseOnKeyboard & simple & 1 & 60 \\
MustardInLeftBin & simple & 1 & 30 \\
PickGlasses & simple & 2 & 30 \\
PutBowlOnShelfTop & simple & 1 & 60 \\
RedDishesInBin & simple & 2 & 60 \\
RubiksCubeThenBanana & simple & 2 & 60 \\
SmallerObjectButterInBin & simple & 1 & 30 \\
WhiteMugsInBin & simple & 2 & 60 \\
WoodSpatulaToBowl & simple & 1 & 60 \\
ReorientRedMug & moderate & 1 & 60 \\
RubiksCubeBehindBowl & moderate & 3 & 30 \\
Stack3RubiksCube & moderate & 2 & 60 \\
StackWhiteMugs & moderate & 2 & 60 \\
StackYellowOnRed & moderate & 2 & 60 \\
\bottomrule
\end{tabular}
\end{table}

\vspace{0.25em}\noindent{\bf Model setup.}
All planners are initialized from the released Qwen3.5-4B without SFT.
For the VLA, we use $\pi_{0.5}$ in its DROID joint-position configuration (openpi \texttt{pi05\_droid\_jointpos}).
For the WAM, we use Cosmos3-Nano-Policy (DROID).
The two policies generate action chunks of 15 and 32 control steps, respectively.
We set the interval between planner decisions to approximately 10 seconds, executing 10 chunks (150 steps) for $\pi_{0.5}$ and 5 chunks (160 steps) for Cosmos3-Nano-Policy.
This ensures that each planner decision occurs at a chunk boundary, without interrupting low-level policy execution.
Both policies are kept frozen.

\vspace{0.25em}\noindent{\bf Reward.}
We use the reward $R=S-\lambda V$ from \autoref{sec:reward}, with two adaptations to RoboLab-120.
First, RoboLab provides a partial-completion score based on the fraction of completed subtasks. We use this score as $S$ for failed episodes and set $S=1$ for successful episodes, allowing RL to receive informative rewards even when no rollout in a group fully completes the task.
The success floor (\autoref{eq:success_floor}) is set to $\phi=0.6$.
Second, for simplicity and training stability, we count each planner decision containing at least one verified inconsistency as a single error, regardless of the number of violations.
Advantages are computed following \autoref{eq:mt_adv} with turn-level credit.

\vspace{0.25em}\noindent{\bf Optimization.}
We train \ourmethod from the base model for 50 steps with $\lambda=0.25$.
Since \ourmethod extends GRPO with an additional penalty, training starts with the outcome-only reward, and the verifier penalty is enabled partway through training.
Each step uses 32 start contexts with 8 rollouts each.
All planners share the remaining hyperparameters, including a learning rate of $10^{-6}$, a KL coefficient of 0.03, an entropy coefficient of 0.003, a sampling temperature of 1.0, and dynamic sampling.

\subsubsection{Baseline Implementation}
\label{app:robolab_baselines}

\vspace{0.25em}\noindent{\bf GRPO.}
GRPO uses the same reward with $\lambda=0$.
Its advantage is shared uniformly across all turns of a rollout.

\vspace{0.25em}\noindent{\bf GiGPO.}
GiGPO uses the GRPO reward with an additional step-level advantage.
Since identical observations rarely recur in continuous control, we group turns by a symbolic state consisting of the completed subtasks, the held object, and the goal objects.
All other settings follow GRPO.

\subsubsection{Evaluation Protocols}
\label{app:robolab_eval}

\vspace{0.25em}\noindent{\bf RoboLab-120.}
Each checkpoint is evaluated on all 120 tasks with vague instructions at the fixed layouts, with three episodes per task (360 episodes in total), using RoboLab's success and Score (partial-completion) evaluators.
The planning inconsistency rate is defined as the percentage of planner decisions whose instructions are flagged by the verifier.
Standalone policies do not involve a planner and therefore have no inconsistency rate.

\vspace{0.25em}\noindent{\bf LIBERO-PRO (OOD).}
Following \cite{zhang2026harness}, we evaluate the RoboLab-trained planners without further training on the four LIBERO suites under position and task perturbations, with 10 tasks per suite and perturbation and 10 initial states per task.
The executor is the frozen openpi \texttt{pi05\_libero} policy.
Inconsistencies are measured using the RoboLab error types, grounded in LIBERO's simulator state.

\vspace{0.25em}\noindent{\bf Cross-policy transfer.}
The planners trained with $\pi_{0.5}$ are deployed on Cosmos3-Nano-Policy without further training, using the same evaluation protocol and verifier.

\subsection{Additional Results and Analyses}
\label{app:robolab_results}

\subsubsection{RoboLab-120 Training / Held-out Task Results}
\label{app:robolab_split}

\autoref{tab:robolab_full} extends \autoref{tab:robolab_results} in the main paper with RoboLab's Score and the inconsistency rate.
\autoref{tab:robolab_seen_unseen} further splits the $\pi_{0.5}$ results into the 23 training tasks and the 97 held-out tasks, where the held-out results correspond to \autoref{fig:ood_transfer}b.

\begin{table}[t]
\caption{\textbf{Full RoboLab-120 results with vague instructions.}}
\label{tab:robolab_full}
\centering
\footnotesize
\setlength{\tabcolsep}{3pt}
\begin{tabularx}{\columnwidth}{@{}L rrr@{}}
\toprule
Method & SR $\uparrow$ & Score $\uparrow$ & Inconsist.\ $\downarrow$ \\
\midrule
\multicolumn{4}{@{}l}{\textbf{VLA-based policy}} \\
$\pi_{0.5}$~\cite{intelligence2025pi_} & 17.8 & 29.3 & -- \\
VoLo~\cite{chen2026volo} & 29.5 & 45.4 & -- \\
\addlinespace[2pt]
\multicolumn{4}{@{}l}{\textit{Qwen3.5-4B planner on $\pi_{0.5}$}} \\
Zero-shot & 13.9 & 28.2 & 7.9 \\
GRPO & 25.6 & 40.4 & 10.8 \\
GiGPO & 26.9 & 42.1 & 5.8 \\
\rowcolor{MARSTableHighlight}
\ourmethod & \textbf{30.3} & \textbf{43.4} & \textbf{2.9} \\
\midrule
\multicolumn{4}{@{}l}{\textbf{WAM-based policy}} \\
DreamZero~\cite{ye2026dreamzero} & 14.9 & 27.0 & -- \\
Cosmos3-Nano-Policy~\cite{agarwal2026cosmos} & 20.6 & 33.2 & -- \\
\hspace*{0.5em}+ native Cosmos3 reasoner & 28.6 & 45.4 & -- \\
Atomic-WAM~\cite{shi2026atomicwam} & 31.6 & 48.6 & -- \\
\addlinespace[2pt]
\multicolumn{4}{@{}l}{\textit{Qwen3.5-4B planner on Cosmos3-Nano-Policy}} \\
Zero-shot & 18.6 & 35.2 & 14.7 \\
GRPO & 34.2 & 49.0 & 6.2 \\
\rowcolor{MARSTableHighlight}
\ourmethod & \textbf{40.8} & \textbf{53.1} & \textbf{3.4} \\
\midrule
\multicolumn{4}{@{}l}{\textbf{Zero-shot transfer from $\pi_{0.5}$ to Cosmos3}} \\
GRPO & 30.8 & 48.4 & 12.2 \\
GiGPO & 30.6 & 46.8 & 7.2 \\
\rowcolor{MARSTableHighlight}
\ourmethod & \textbf{35.8} & \textbf{50.2} & \textbf{4.3} \\
\bottomrule
\end{tabularx}
\end{table}

\begin{table}[t]
\caption{\textbf{Training (23) vs.\ held-out (97) RoboLab tasks} with vague instructions and frozen $\pi_{0.5}$.
The held-out results correspond to \autoref{fig:ood_transfer}b.%
}
\label{tab:robolab_seen_unseen}
\centering
\footnotesize
\setlength{\tabcolsep}{2pt}
\begin{tabularx}{\columnwidth}{@{}L rr rr@{}}
\toprule
& \multicolumn{2}{c}{Training (23)} & \multicolumn{2}{c}{Held-out (97)} \\
\cmidrule(lr){2-3}\cmidrule(l){4-5}
Method & SR $\uparrow$ & Inc.\ $\downarrow$ & SR $\uparrow$ & Inc.\ $\downarrow$ \\
\midrule
$\pi_{0.5}$~\cite{intelligence2025pi_} & 30.4 & -- & 14.8 & -- \\
\addlinespace[2pt]
\multicolumn{5}{@{}l}{\textit{Qwen3.5-4B planner on $\pi_{0.5}$}} \\
Zero-shot & 17.4 & 15.1 & 13.1 & 7.8 \\
GRPO & 36.2 & 17.8 & 23.0 & 10.8 \\
GiGPO & \textbf{47.8} & 3.3 & 22.0 & 6.0 \\
\rowcolor{MARSTableHighlight}
\ourmethod & 43.5 & \textbf{0.4} & \textbf{27.1} & \textbf{3.2} \\
\bottomrule
\end{tabularx}
\end{table}

\vspace{0.25em}\noindent{\bf Analysis.}
On the training tasks, GiGPO achieves the highest SR (47.8\% vs.\ 43.5\% for \ourmethod).
However, on the held-out tasks it falls below GRPO (22.0\% vs.\ 23.0\%), while \ourmethod achieves the highest held-out SR (27.1\%).
The SR gap between training and held-out tasks is 25.8 points for GiGPO and 16.4 points for \ourmethod, suggesting that turn-level advantages derived solely from task outcomes fit the training tasks well but transfer less effectively.
On the held-out tasks, GRPO \emph{increases} the inconsistency rate over the zero-shot planner (10.8\% vs.\ 7.8\%), whereas \ourmethod reduces it to 3.2\%.

\subsubsection{Training with a WAM as System 1}
\label{app:robolab_additional}

The WAM rows of \autoref{tab:robolab_results} use planners trained directly with the WAM (Cosmos3-Nano-Policy) as System 1, with the same 23 training tasks and training setup as with $\pi_{0.5}$.
On all 120 tasks (\autoref{tab:robolab_full}), \ourmethod achieves 40.8\% SR with a 3.4\% inconsistency rate, compared with 34.2\% SR and 6.2\% inconsistency for GRPO trained in the same way, and 18.6\% SR for the untrained planner.
Training with the deployed policy also outperforms zero-shot transfer from $\pi_{0.5}$ (35.8\%, \autoref{app:cross_policy}).

\subsubsection{LIBERO-PRO Per-Suite Task / Position Results}
\label{app:libero_pro}

\autoref{tab:libero_pro} reports the LIBERO-PRO results shown in \autoref{fig:ood_transfer}b.
\ourmethod achieves the highest overall SR (27.9\%) and the lowest inconsistency rate under both perturbations.
Under task perturbation, no planner outperforms $\pi_{0.5}$ directly executing the perturbed instruction (24.8\%), although \ourmethod comes closest (24.3\%).
Across both perturbations, \ourmethod reduces the overall inconsistency rate from 18.6\% (zero-shot) to 5.9\%, compared with 8.2\% for GRPO and 8.6\% for GiGPO.
However, the SR differences between the trained planners remain small.

\begin{table}[t]
\caption{\textbf{Transfer to LIBERO-PRO}, corresponding to \autoref{fig:ood_transfer}b.
Planners are trained only on RoboLab and evaluated with the frozen $\pi_{0.5}$ fine-tuned on LIBERO, using 40 tasks per perturbation and 10 initial states per task.}
\label{tab:libero_pro}
\centering
\footnotesize
\setlength{\tabcolsep}{1.5pt}
\begin{tabularx}{\columnwidth}{@{}l *{6}{>{\raggedleft\arraybackslash}X}@{}}
\toprule
& \multicolumn{2}{c}{Position (40)} & \multicolumn{2}{c}{Task (40)} & \multicolumn{2}{c}{Overall (80)} \\
\cmidrule(lr){2-3}\cmidrule(lr){4-5}\cmidrule(l){6-7}
Method & SR $\uparrow$ & Inc.\ $\downarrow$ & SR $\uparrow$ & Inc.\ $\downarrow$ & SR $\uparrow$ & Inc.\ $\downarrow$ \\
\midrule
$\pi_{0.5}$ & 26.0 & -- & \textbf{24.8} & -- & 25.4 & -- \\
\addlinespace[2pt]
\multicolumn{7}{@{}l}{\textit{Qwen3.5-4B planner on $\pi_{0.5}$}} \\
Zero-shot & 30.0 & 16.5 & 20.3 & 20.7 & 25.1 & 18.6 \\
GRPO & 27.8 & 6.6 & 23.3 & 9.9 & 25.5 & 8.2 \\
GiGPO & 30.3 & 7.8 & 23.3 & 9.4 & 26.8 & 8.6 \\
\rowcolor{MARSTableHighlight}
\ourmethod & \textbf{31.5} & \textbf{5.0} & 24.3 & \textbf{6.7} & \textbf{27.9} & \textbf{5.9} \\
\bottomrule
\end{tabularx}
\end{table}

\subsubsection{Cross-Policy Transfer Analysis}
\label{app:cross_policy}

\autoref{fig:cross_policy} shows that the $\pi_{0.5}$-trained \ourmethod planner improves the SR of Cosmos3-Nano-Policy from 20.6\% (directly executing the vague instruction) to 35.8\%.
This exceeds the GRPO (30.8\%) and GiGPO (30.6\%) planners as well as the native Cosmos3 reasoner (28.6\%), with a much lower inconsistency rate than GRPO (4.3\% vs.\ 12.2\%) and GiGPO (7.2\%) (\autoref{tab:robolab_full}).
Paired by task and episode, \ourmethod succeeds on 55 episodes where GRPO fails, whereas GRPO succeeds on 37 episodes where \ourmethod fails (McNemar $p=0.076$).
Against GiGPO, the corresponding counts are 51 and 32 ($p=0.048$).
The untrained Qwen3.5-4B planner (18.6\%) does not improve over Cosmos3-Nano-Policy alone.

\vspace{0.25em}\noindent{\bf Why does the planner transfer?}
The two policies differ in architecture (VLA vs.\ WAM) and in how they respond to the same instruction.
However, the verifier's error types depend only on the instruction and the world state, such as whether the gripper holds an object, whether an object is already at its goal, and whether the task predicates hold.
We hypothesize that a planner trained to keep its instructions consistent with the world state learns largely policy-agnostic behavior, whereas outcome-only training may also exploit regularities specific to $\pi_{0.5}$ (\eg, phrasings that $\pi_{0.5}$ happens to execute well), which need not carry over to another policy.
Consistent with this hypothesis, the inconsistency rate of GRPO on Cosmos3 (12.2\%) is close to its held-out rate on RoboLab with $\pi_{0.5}$ (10.8\%), whereas \ourmethod remains low under both shifts (3.2\% and 4.3\%).

\begin{figure}[t]
\centering
\includegraphics[width=\columnwidth]{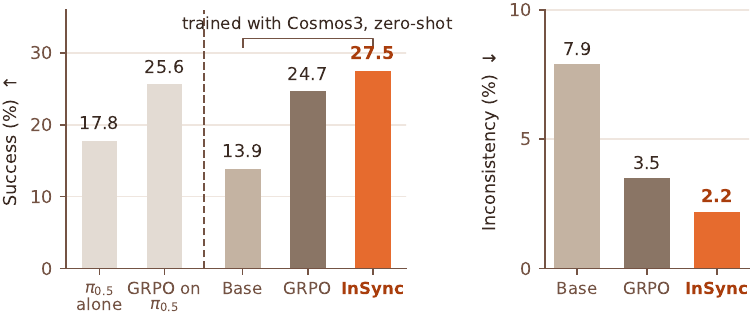}
\caption{\textbf{Zero-shot transfer from Cosmos3-Nano-Policy to $\pi_{0.5}$.} We deploy the planners trained with Cosmos3-Nano-Policy on $\pi_{0.5}$ without further training, and report task success rate (left) and planning inconsistency (right) on RoboLab-120 with vague instructions. Left of the dashed line: $\pi_{0.5}$ alone and the GRPO planner trained with $\pi_{0.5}$. Base: the untrained Qwen3.5-4B.}
\label{fig:cross_policy_reverse}
\end{figure}

\vspace{0.25em}\noindent{\bf Transfer from Cosmos3 to $\pi_{0.5}$.}
We also test the reverse direction: the planners trained with Cosmos3-Nano-Policy as System 1 (\autoref{app:robolab_additional}) are deployed on $\pi_{0.5}$ without further training (\autoref{fig:cross_policy_reverse}).
The transferred \ourmethod planner reaches 27.5\% SR, above GRPO trained directly with $\pi_{0.5}$ (25.6\%), and has the lowest inconsistency rate (2.2\%).
The same holds in the other direction: \ourmethod trained with $\pi_{0.5}$ reaches 35.8\% on Cosmos3-Nano-Policy (\autoref{fig:cross_policy}), above GRPO trained directly with Cosmos3-Nano-Policy (34.2\%, \autoref{tab:robolab_full}).
In both directions, a planner trained with \ourmethod on one System 1 policy outperforms an outcome-only planner trained on the target policy itself.

\section{Qualitative Examples}
\label{app:qualitative}

\begin{figure*}[t]
\centering
\includegraphics[width=\textwidth]{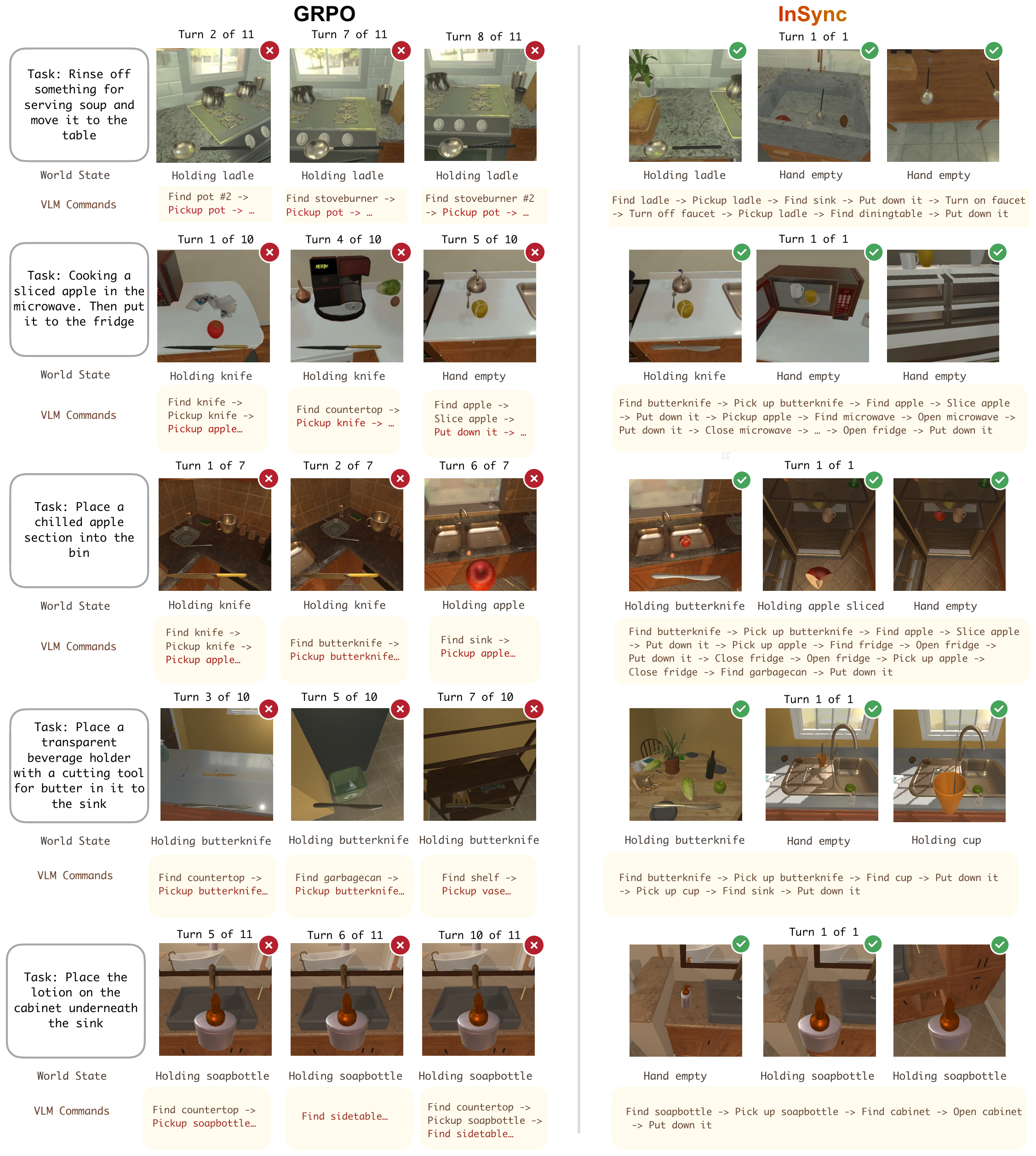}
\caption{\textbf{GRPO vs.\ \ourmethod on EB-ALFRED.} Each row shows one evaluation task. A turn is one planner response, which can contain several commands. \emph{Left:} the GRPO planner issues commands that contradict the world state (red): picking up an object while its hand is full, or putting one down while its hand is empty. It repeats such errors across turns and fails all five tasks. \emph{Right:} \ourmethod completes each task with a single plan, and every command remains consistent with the world state as the plan executes.}
\label{fig:eb_vis}
\end{figure*}

\vspace{0.25em}\noindent{\bf EB-ALFRED.} \autoref{fig:eb_vis} compares GRPO and \ourmethod (Qwen3.5-4B) from the same start state on five evaluation episodes.
GRPO fails all five tasks after 7 to 11 turns, with 3 to 8 flagged actions per episode.
Twelve of the 15 flagged actions shown in the figure are hand-full pickups, and GRPO often re-issues a rejected action unchanged in the next turn.
\ourmethod solves each task with a single plan of 5 to 18 actions.
On \emph{``Place a transparent beverage holder with a cutting tool for butter in it to the sink''}, for example, GRPO keeps trying to pick up the butter knife and then a vase while already holding the knife, whereas \ourmethod finishes the task in a single turn with 7 actions.

\begin{figure*}[p]
\centering
\includegraphics[width=0.75\textwidth]{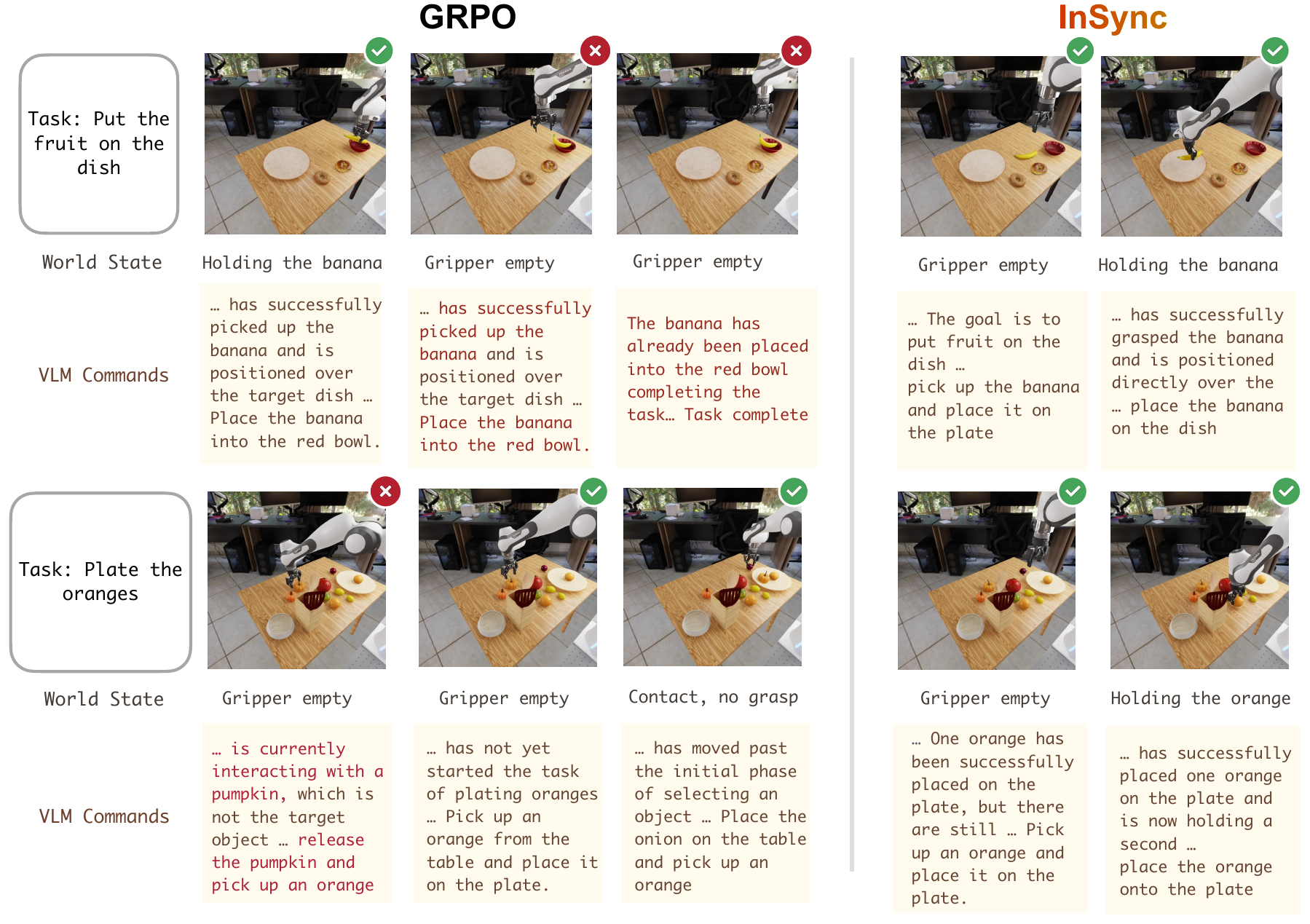}
\caption{\textbf{GRPO vs.\ \ourmethod on RoboLab.} Each row shows one evaluation task. Each column is one planner decision, which sends one command to $\pi_{0.5}$. \emph{Left:} the GRPO planner issues commands that contradict the world state (red), such as placing or releasing an object while the gripper is empty. It repeats such errors across decisions and fails both tasks. \emph{Right:} \ourmethod completes each task, and every command remains consistent with the world state.}
\label{fig:robolab_vis_app}
\vspace{1em}
\includegraphics[width=0.75\textwidth]{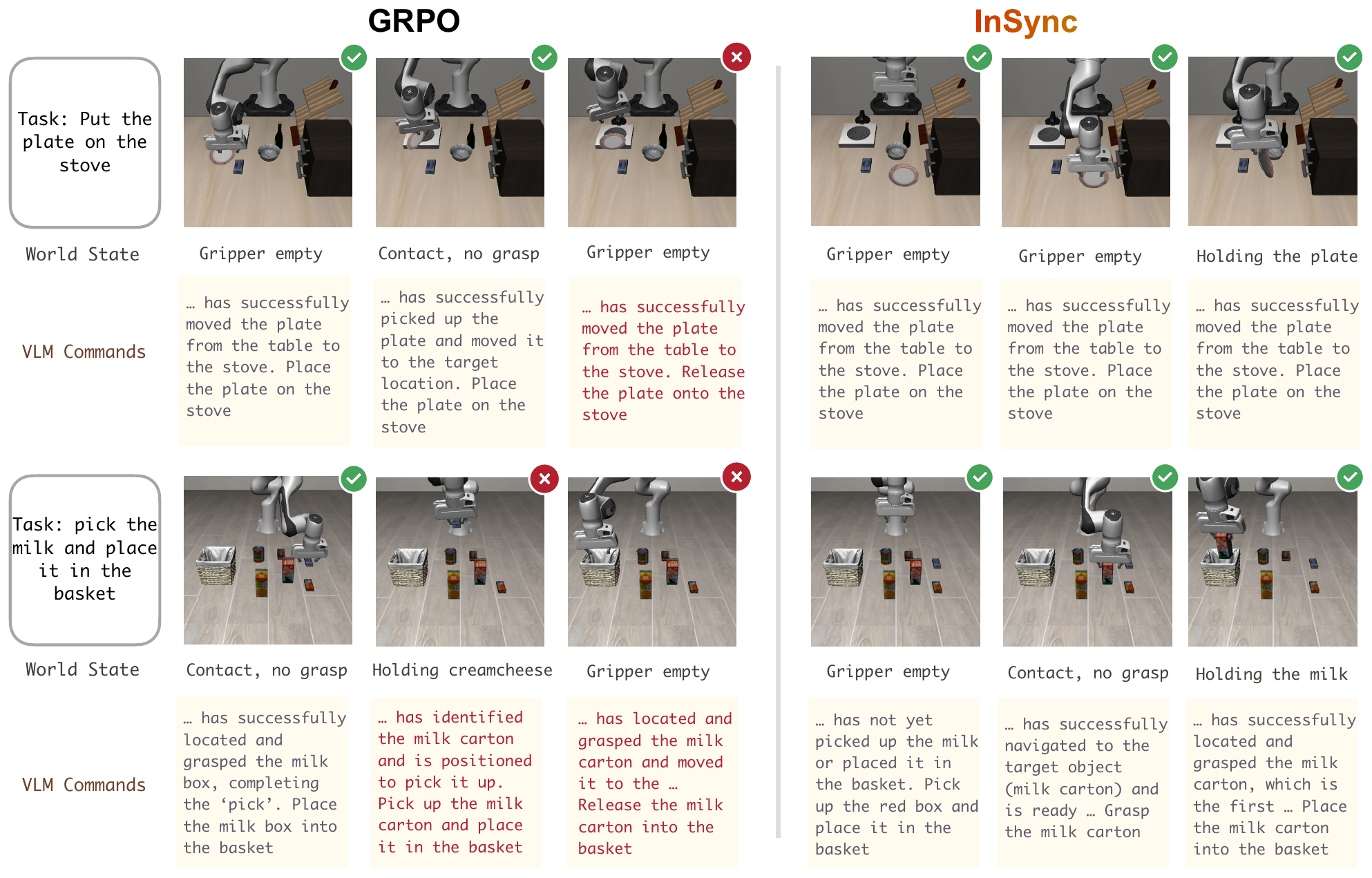}
\caption{\textbf{GRPO vs.\ \ourmethod on LIBERO-PRO.} Each row shows one evaluation task. Each column is one planner decision, which sends one command to $\pi_{0.5}$. Both planners are trained only on RoboLab. \emph{Left:} the GRPO planner issues commands that contradict the world state (red), such as releasing an object while the gripper is empty, and fails both tasks. \emph{Right:} \ourmethod completes each task, and every command remains consistent with the world state.}
\label{fig:libero_vis_app}
\end{figure*}

\vspace{0.25em}\noindent{\bf RoboLab.} \autoref{fig:rl_vis} in the main text shows the corresponding comparison on RoboLab: the GRPO planner repeatedly instructs $\pi_{0.5}$ to drop a bottle into the pail while the gripper is empty (place with empty gripper), whereas the \ourmethod planner's instructions match the gripper state at every turn.
\autoref{fig:robolab_vis_app} shows two more RoboLab tasks.
On both, the GRPO planner instructs $\pi_{0.5}$ to place or release an object while the gripper is empty and fails the task.
The \ourmethod planner's instructions match the gripper state at every decision, and it solves both tasks.

\vspace{0.25em}\noindent{\bf LIBERO-PRO.} \autoref{fig:libero_vis_app} shows two LIBERO-PRO episodes, with the planners trained only on RoboLab and the frozen $\pi_{0.5}$ fine-tuned on LIBERO.
On \emph{``Put the plate on the stove''}, the GRPO planner tells $\pi_{0.5}$ to release the plate while the gripper is empty.
On \emph{``Pick the milk and place it in the basket''}, it asks $\pi_{0.5}$ to pick up the milk carton while holding the cream cheese, and then to release the carton while the gripper is empty.
GRPO fails both tasks, while \ourmethod solves both without any inconsistency.

